\documentclass[11pt]{article}
\usepackage{commands}
\usepackage{flafter}
\usepackage{tikz}
\usetikzlibrary{arrows.meta,calc,positioning,decorations.pathreplacing,patterns,backgrounds,fit,shapes.geometric}
\usepackage{pgfplots}
\pgfplotsset{compat=1.18}
\newcommand{\Hedge}{\operatorname{Hedge}}
\newcommand{\HG}{\textup{\textsc{HarvestGain}}}

\definecolor{AlgCol}{HTML}{D9862C}   
\definecolor{BaseCol}{HTML}{8A8A8A}  
\definecolor{ExpA}{HTML}{3C78A8}     
\definecolor{ExpB}{HTML}{C95D55}
\definecolor{ExpC}{HTML}{2A8C82}
\definecolor{ExpD}{HTML}{7B5EA7}
\definecolor{GoodCol}{HTML}{2E8B57}
\definecolor{BadCol}{HTML}{C0392B}
\definecolor{WinCol}{HTML}{FDF1E1}   
\definecolor{LevelCol}{HTML}{C9CED3} 

\tikzset{
  expo axis/.style={-{Latex[length=2mm]},black!50},
  level line/.style={LevelCol,thin},
  level label/.style={font=\scriptsize,text=black!60},
  baseline path/.style={BaseCol,line width=1.5pt,line cap=round},
  alg path/.style={AlgCol,line width=2.2pt,line cap=round,line join=round},
  expert path/.style={line width=1.3pt,line cap=round,line join=round},
  harvest window/.style={fill=WinCol,draw=AlgCol!55,dashed},
  event dot/.style={circle,fill=#1,draw=white,line width=0.4pt,inner sep=0pt,minimum size=5pt},
  good mark/.style={GoodCol,line width=1pt},
  bad mark/.style={BadCol,line width=1pt},
  small label/.style={font=\scriptsize},
  tiny label/.style={font=\tiny},
}
\pgfplotsset{
  expo plot/.style={
    axis lines=left,
    axis line style={black!50,-{Latex[length=2mm]}},
    tick label style={font=\scriptsize},
    label style={font=\small},
    every axis plot/.append style={line join=round,line cap=round},
    enlargelimits=false,
    clip=false,
  },
}

\makeatletter
\renewcommand{\paragraph}{\@startsection{paragraph}{4}{\z@}%
  {1.75ex \@plus1ex \@minus.2ex}{-1em}%
  {\normalfont\normalsize\bfseries}}
\providecommand{\theHALG@line}{}
\renewcommand{\theHALG@line}{\thealgorithm.\arabic{ALG@line}}
\makeatother

\usepackage{comment}
\title{A Few Experts Suffice: Near-Optimal (Private) \\ Online Learning with Limited Subscriptions}

\author{%
\begin{tabular}{c@{\hspace{3em}}c@{\hspace{3em}}c}
Hilal Asi\thanks{Apple.} & Vitaly Feldman\footnotemark[1] & Satyen Kale\footnotemark[1] \\[1ex]
Tomer Koren\thanks{School of Computer Science and AI, Tel Aviv University.} & Mihir Singhal\thanks{University of California, Berkeley; research done during an internship at Apple.} & Kunal Talwar\footnotemark[1]
\end{tabular}}

\date{}

\begin{document}
\pagenumbering{gobble}
\maketitle
\begin{abstract}

Online prediction with expert advice is a fundamental problem in sequential decision making and machine learning. Over $T$ rounds with $N$ experts, standard algorithms such as multiplicative weights achieve the optimal regret $O(\sqrt{T\log N})$ relative to the best expert in hindsight. We ask: how many distinct experts must a learner use to achieve near-optimal regret? The learner observes the performance of all experts but may follow only those it has \emph{subscribed} to, switching freely among them. Since each switch adds at most one new expert, classical results on limited switching imply that $\Ot(\sqrt{T})$ subscriptions suffice against an oblivious adversary.

We show that far fewer subscriptions suffice. We give an efficient algorithm that achieves regret $\Ot(\sqrt{T})$ against any oblivious adversary while subscribing to only polylogarithmically many experts, even though near-optimal regret requires polynomially many switches. We complement this with a lower bound showing that $\Omega(\log N)$ subscriptions are necessary even for sublinear regret.

As an application, we determine the optimal regret for differentially private online prediction against oblivious adversaries, up to polylogarithmic factors. We obtain an $\eps$-differentially private algorithm with expected regret $\Ot(\sqrt{T}+1/\eps)$, matching a lower bound that holds even for stochastic losses under approximate differential privacy. Thus, for private online prediction, oblivious adversaries are no harder than stochastic ones, even under pure differential privacy. We also achieve the same regret bound for differentially private online convex optimization in every fixed dimension, resolving its optimal rate up to polylogarithmic factors.
\end{abstract}

\clearpage
\pagenumbering{arabic}
\section{Introduction}

Online prediction with expert advice~\cite{LittlestoneWarmuth94,FreundS97} is a fundamental framework for sequential decision making in a changing environment. Over $T$ rounds, a learner chooses one of $N$ experts in each round and then observes the gains $g^i_t\in[0,1]$ of all experts $i\in[N]$, which are chosen by an adversary. The performance of such an algorithm is typically measured by its \emph{regret}: the difference between the cumulative gain of the best expert in hindsight, $\max_{i\in[N]}\sum_{t=1}^T g^i_t$, and the algorithm's gain. Classical algorithms such as multiplicative weights guarantee regret $O(\sqrt{T\log N})$, which is optimal~\cite{CesaBianchiLugosi06}.

Among the many variants of this problem~\cite{CesaBianchiLugosi06}, a well-studied one limits how often the learner may switch between experts, motivated, for instance, by transaction costs in portfolio selection~\cite{BlumKalai99}. As in this line of work, we assume that the adversary is \emph{oblivious}, i.e., that the gain sequence is fixed in advance, independently of the learner's random choices. Against oblivious adversaries, limited switching is well understood: $\widetilde{\Theta}(\sqrt{T})$ switches are necessary and sufficient for near-optimal regret~\cite{KalaiVempala05,GeulenVW10,AltschulerTalwar18}.\footnote{Throughout, $\widetilde O(\cdot)$, $\widetilde\Omega(\cdot)$, and $\widetilde\Theta(\cdot)$ hide factors polylogarithmic in $N$ and $T$, and in $\frac 1 \delta$ for the results for $(\eps,\delta)$-differential privacy.}

In this work, we study a related but fundamentally different resource: the number of \emph{distinct} experts that the learner uses. The learner observes the gains of all experts, but in each round it may follow only an expert it has \emph{subscribed} to. It may subscribe to new experts at any time and switch freely among its subscribed experts, and its cost is the total number of subscriptions. Subscription costs arise naturally in applications. In network routing, each installed route consumes a routing-table entry, whereas moving traffic among installed routes is free. In financial prediction, acting on an analyst's current recommendations may require a subscription, while past recommendations and their realized performance may be public, so the learner can evaluate analysts before subscribing to them. To our knowledge, this model has not been studied before. It differs from prediction with limited advice, where the learner observes only a few experts in each round~\cite{SeldinBCA14,Kale14}, and from the memory-bounded experts problem, where the learner observes all experts but has memory sublinear in their number~\cite{SrinivasWXZ22,PengZ23,PengR23}. We ask: \emph{how many subscriptions are needed for near-optimal regret?}

Limiting the number of subscriptions also turns out to be a compelling approach to private online prediction~\cite{JainKoTh12,AsiFeKoTa23,AsiFeKoTa23b,AsiKoLiTa24}, which was our original motivation. The best previous private algorithms build on limited switching, as each switch in those algorithms incurs privacy cost. An algorithm with few subscriptions needs private estimates of the cumulative gains of only the few experts it follows: it can switch among them freely, as post-processing of these estimates, and only its few decisions about which experts to subscribe to, and when need to be privatized.

\subsection{Contributions}
Since each switch adds at most one new expert, bounds on switching imply bounds on subscriptions; in particular, $\widetilde O(\sqrt{T})$ subscriptions suffice for regret $\widetilde O(\sqrt{T})$. Our main result shows that far fewer subscriptions suffice.

\begin{thm}[\cref{thm:main}, informal version]
There is an efficient algorithm for online prediction with expert advice that, against any oblivious adversary, has regret $\widetilde O(\sqrt{T})$ with probability at least $1-1/T$ and subscribes to at most $\polylog(N,T)$ experts on every execution.
\end{thm}

Thus, although near-optimal regret requires $\widetilde\Omega(\sqrt{T})$ switches, polylogarithmically many distinct experts suffice. Such an algorithm must switch polynomially often among a small pool of experts, so, unlike for lazy algorithms, its number of subscriptions cannot be bounded through its number of switches. We also show that some dependence on $N$ is unavoidable:

\begin{thm}[\cref{thm:lowerbound}, informal version]
Any algorithm for online prediction with expert advice that has expected regret at most $T/2$ against every oblivious adversary must subscribe to $\Omega(\min(\log N,T))$ distinct experts in expectation on some input.
\end{thm}

Our upper bound relies on the adversary being oblivious: against an adaptive adversary, regret below $T/2$ can require $\Omega(T)$ subscriptions, already with $T$ experts (\Cref{thm:lowerbound-adaptive}).

At a high level, our algorithm is guided by a simple intuition: we need to subscribe to a new expert if it transitions from being suboptimal to being near-optimal. For this to happen, its gain during this transition must be better on average than that the previous optimum. Thus if we are able to subscribe to such an expert during the transition, we can end up with total gain more than the optimal arm. We analyze the algorithm's \emph{advantage} over each expert (its cumulative gain minus that of the expert). To achieve this increase in advantage, we subscribe when the advantage of an expert falls below a threshold, chosen randomly from a carefully designed distribution. We argue that a softmin of these advantages increases in expectation by a multiplicative factor, every time we subscribe. As this advantage can only double $\log T$ times, this gives us an upper bound on the number of subscriptions.


\paragraph{Application to private online prediction.}
Differential privacy (DP)~\cite{DworkMNS06,DworkRoth14} is the standard notion of privacy in data analysis, and a long line of work has studied online prediction with expert advice under DP~\cite{DworkNR10,SmithTh13,JainTh14,AgarwalS17,AsiFeKoTa23,AsiFeKoTa23b,AsiKoLiTa24}. Two gain sequences are adjacent if they differ in a single round (in which the gains of all experts may change), and the output of the algorithm is its sequence of predictions. We write $(\eps,\delta)$-DP for approximate DP and $\eps$-DP for pure DP, where $\delta=0$. Three adversary models have been studied: stochastic adversaries, which draw the gains independently from a fixed distribution; oblivious adversaries, which fix the gain sequence in advance; and adaptive adversaries, which respond to the learner's past predictions. Adaptive adversaries are strictly harder under DP~\cite{AsiFeKoTa23}, but whether oblivious adversaries are harder than stochastic ones has remained open.

Against stochastic adversaries, regret $\widetilde O(\sqrt{T}+1/\eps)$ is achievable~\cite{AsiFeKoTa23}. Against oblivious adversaries, the best known bounds are $\widetilde O(\sqrt{T}+\min(\sqrt{N}/\eps,T^{1/3}/\eps^{2/3}))$ under approximate DP~\cite{AgarwalS17,AsiKoLiTa24} and $\widetilde O(\sqrt{T}+\min(N,\sqrt{T})/\eps)$ under pure DP~\cite{AgarwalS17,AsiFeKoTa23}. Thus for large $N$, the privacy term has a polynomial dependence on $T$. The strongest of these guarantees come from lazy algorithms, which switch rarely in order to limit the number of decisions that must be privatized, and a matching lower bound shows that the $T^{1/3}/\eps^{2/3}$ overhead is unavoidable for a natural class of low-switching algorithms~\cite{AsiKoLiTa24}. We show that bounded subscriptions allow us to circumvent this barrier:

\begin{thm}[\cref{thm:main-dp}, informal version]
There is an efficient $\eps$-differentially private algorithm for online prediction with expert advice that has expected regret $\widetilde O(\sqrt{T}+1/\eps)$ against any oblivious adversary.
\end{thm}

Since an $\widetilde\Omega(\sqrt{T}+1/\eps)$ lower bound holds even against stochastic adversaries under approximate DP~\cite{SteinkeU17,AsiFeKoTa23}, this bound is optimal up to polylogarithmic factors. It therefore settles the question above: for private online prediction, oblivious adversaries are no harder than stochastic ones, even under pure DP.

At a high level, we use the binary tree mechanism~\cite{DworkNR10,ChanSS11} to privately track the cumulative gains of the polylogarithmically many subscribed experts. Following or switching among subscribed experts is post-processing of these estimates and incurs no additional privacy cost. The remaining data-dependent decisions (which experts to sample and subscribe to, and when to end each epoch) are few, and we privatize them using the exponential mechanism~\cite{McSherryT07} and the sparse vector technique~\cite{DworkRoth14}.

\paragraph{Private online convex optimization.}
Our results also yield near-optimal guarantees for differentially private \emph{online convex optimization} (DP-OCO) in every fixed dimension. Here, the learner chooses points from a convex set $\mathcal K\subseteq\mathbb R^d$ of diameter at most $1$: in each round $t$, it selects $x_t\in\mathcal K$ and then observes a convex, $1$-Lipschitz loss function $f_t:\mathcal K\to[0,1]$, where the loss sequence is fixed by an oblivious adversary.\footnote{Here we use losses rather than gains, as is standard for convex problems.} The goal is to minimize regret relative to the best fixed point in hindsight, $\min_{x \in \mathcal{K}} \sum_{t=1}^T f_t(x)$. Lazy algorithms achieve regret $\widetilde O(\sqrt{T}+\sqrt{d}\,T^{1/3}/\eps^{2/3})$ under approximate DP~\cite{AsiKoLiTa24}, and in dimensions $d=1,2$ a different approach achieves the near-optimal rate $\widetilde O(\sqrt{T}+1/\eps)$, even without convexity~\cite{akst23}. Whether this rate is achievable in every fixed dimension has remained open. Running our private algorithm on a $(1/T)$-net of $\mathcal K$, which has $N=T^{O(d)}$ points, resolves this question. Since this reduction uses only the Lipschitz property of the losses, convexity is not needed (the proof is standard and we defer it to \Cref{app:oco}). 

\begin{cor}\label{cor:oco}
For every $0<\eps\le1$, there is an $\eps$-differentially private algorithm for online optimization of $1$-Lipschitz losses $f_t:\mathcal K\to[0,1]$ over a set $\mathcal K\subseteq\mathbb R^d$ of diameter at most $1$ that has expected regret $\widetilde O(d^2\sqrt{T}+d^5/\eps)$ against any oblivious adversary.
\end{cor}

In every fixed dimension, the regret is $\widetilde O(\sqrt{T}+1/\eps)$, which matches the lower bound for stochastic losses under approximate DP up to polylogarithmic factors. This comes at the cost of a worse polynomial dependence on $d$ and a running time of $T^{O(d)}$.

\paragraph{Open problems.}
Our work raises many natural questions. Our algorithm subscribes to a number of experts that is polylogarithmic in both $N$ and $T$, whereas our lower bound is $\Omega(\log N)$. It is natural to ask if a dependence on $T$ is necessary, and if the polylogarithmic factors can be improved. Our algorithm also pays a polylogarithmic overhead in the regret and we  leave open whether regret $O(\sqrt{T\log N})$ can be achieved with polylogarithmically many subscriptions. For private online prediction, our bounds are tight only up to polylogarithmic factors. Finally, for private online convex optimization, our algorithm has a large polynomial dependence on $d$ and a running time of $T^{O(d)}$; achieving the optimal rate with polynomial dependence on $d$ in polynomial time remains open.

\subsection{Related work}\label{sec:related}

\paragraph{Online prediction with experts.}
The problem of online learning with experts has a long and rich history, starting with the work of Blackwell~\cite{Blackwell56} and Hannan~\cite{Hannan57} in the 1950s. The multiplicative-weights/Hedge algorithm, which achieves regret $O(\sqrt{T\log N})$, is due to Littlestone and Warmuth~\cite{LittlestoneWarmuth94} and Freund and Schapire~\cite{FreundS97}; the follow-the-perturbed-leader approach of Hannan was revived by Kalai and Vempala~\cite{KalaiVempala05}. There is by now a large literature on variants of the basic experts problem, and we refer the reader to the book by Cesa-Bianchi and Lugosi~\cite{CesaBianchiLugosi06} for a more complete treatment.

\paragraph{Switching costs and limited switching.}
Controlling the number of switches in online learning has a long history as well, originally motivated by transaction costs in portfolio selection~\cite{BlumKalai99} and by metrical task systems~\cite{BlumBurch00}. Experts with switching costs were studied by Geulen, Vöcking, and Winkler~\cite{GeulenVW10}, who showed that variants of Hedge achieve regret $\Ot(\sqrt{T})$ while switching only $O(\sqrt{T})$ times. For a bounded number of switches, Altschuler and Talwar~\cite{AltschulerTalwar18} give tight bounds on the achievable regret, and in particular show that any algorithm with regret $\Ot(\sqrt{T})$ must switch $\widetilde\Omega(\sqrt{T})$ times. Switching costs have also been studied for bandits~\cite{CesaBianchiDS13,DekelDKP14,AmirAKL22} and for online convex optimization with a budget on the number of switches~\cite{ShermanKoren21,akst23,AgarwalKaSiTh24}. Since an algorithm that switches $S$ times subscribes to at most $S+1$ distinct experts, all of these results imply upper bounds on the number of subscriptions, but, by the above lower bound, they cannot yield fewer than $\widetilde\Omega(\sqrt{T})$ subscriptions at regret $\Ot(\sqrt{T})$. To our knowledge, the natural subscription-cost version of the online prediction problem has not been studied, and does not appear to yield to existing tools in the literature: our algorithm switches between its subscribed experts polynomially many times.

\paragraph{Limited advice, memory, and computation.}
Several other models restrict the learner's access to the experts. In prediction with limited advice, the learner observes the advice or losses of only a few experts in each round~\cite{SeldinBCA14,Kale14}, and in budgeted prediction, each expert it queries incurs a cost, subject to a budget in each round~\cite{AminKTT15}. In our model, by contrast, the learner observes all experts but may follow only those it has subscribed to. Other works limit the learner's resources. In the memory-bounded experts problem, the learner observes all experts, as in our model, but has memory sublinear in their number~\cite{SrinivasWXZ22,PengZ23,AamandCNS23,PengR23,WoodruffZZ23}. Hazan and Koren~\cite{HazanK16} instead bound the learner's computation: given an optimization oracle that returns the best expert so far, their algorithm attains vanishing regret in $\widetilde O(\sqrt{N})$ total time, reading only a small fraction of the loss values in each round. These algorithms also maintain a small pool of experts, but the pool's membership may change over time, and they are not designed to limit the number of distinct experts that the learner follows. As for subscriptions, adaptive adversaries make the memory-bounded problem markedly harder~\cite{PengZ23,PengR23}.

\paragraph{Differentially private online learning.}
Differential privacy~\cite{DworkRoth14} for online learning was first considered by Dwork, Naor, Pitassi, and Rothblum~\cite{DworkNR10}, who introduced the binary-tree mechanism for continual observation and studied the experts problem. Private online learning in the model used here, where the entire sequence of predictions must be private, was initiated by Jain, Kothari, and Thakurta~\cite{JainKoTh12} and further developed by Thakurta and Smith~\cite{SmithTh13}. For online prediction from experts, Jain and Thakurta~\cite{JainTh14} obtained regret $\Ot(\sqrt{T}/\eps)$ under approximate differential privacy, and Agarwal and Singh~\cite{AgarwalS17} showed that $\eps$-differential privacy can be obtained with regret $\Ot(\sqrt{T}+N/\eps)$. 
For the experts problem with large $N$, the best known rates were obtained via lazy algorithms that limit switching, thereby reducing the number of decisions that must be privatized~\cite{AsiFeKoTa23,akst23,AgarwalKaSiTh24,AsiKoLiTa24}. Asi, Feldman, Koren, and Talwar~\cite{AsiFeKoTa23} showed separations between different types of adversaries for private experts, and Asi, Koren, Liu, and Talwar~\cite{AsiKoLiTa24} proved a matching lower bound of $T^{1/3}/\eps^{2/3}$ for a natural class of low-switching algorithms. Our private algorithm circumvents this barrier by limiting the number of distinct experts rather than the number of switches, and thereby closes the gap with the $\Ot(\sqrt{T}+1/\eps)$ rate known for the offline stochastic setting.

\section{Technical overview}\label{sec:overview}


In this section, we explain how to achieve near-optimal regret with only
polylogarithmically many subscriptions. We begin with two motivating
examples that illustrate how accumulated gains can delay future
subscriptions. We then develop the main algorithmic
ideas, outline their analysis, and explain how the approach extends to
differential privacy. We focus on the main ideas and intuitions,
leaving the complete algorithm and analyses to \cref{sec:main-proof} and its private version in
\cref{sec:dp}.

\paragraph{Problem setting.} There are $N$ experts and $T$ rounds. In round $t$, each expert $i$ has a gain $g^i_t\in[0,1]$, fixed in advance by an oblivious adversary. The algorithm follows one of the experts it has subscribed to (possibly subscribing to new experts first), and then the gains of all $N$ experts are revealed. Thus the algorithm observes the gains of every expert, and returning to a previously used expert is free. Regret is the cumulative gain of the best expert minus that of the algorithm. 

\subsection{Two motivating examples}\label{sec:overview-examples}
The central challenge is to decide when a change in expert performance warrants a new subscription. The following two examples illustrate why new subscriptions can be necessary, but also why reacting to every improving expert is wasteful. They motivate a key principle of our approach: the learner’s past gains can allow it to delay future subscriptions without sacrificing its regret guarantee.

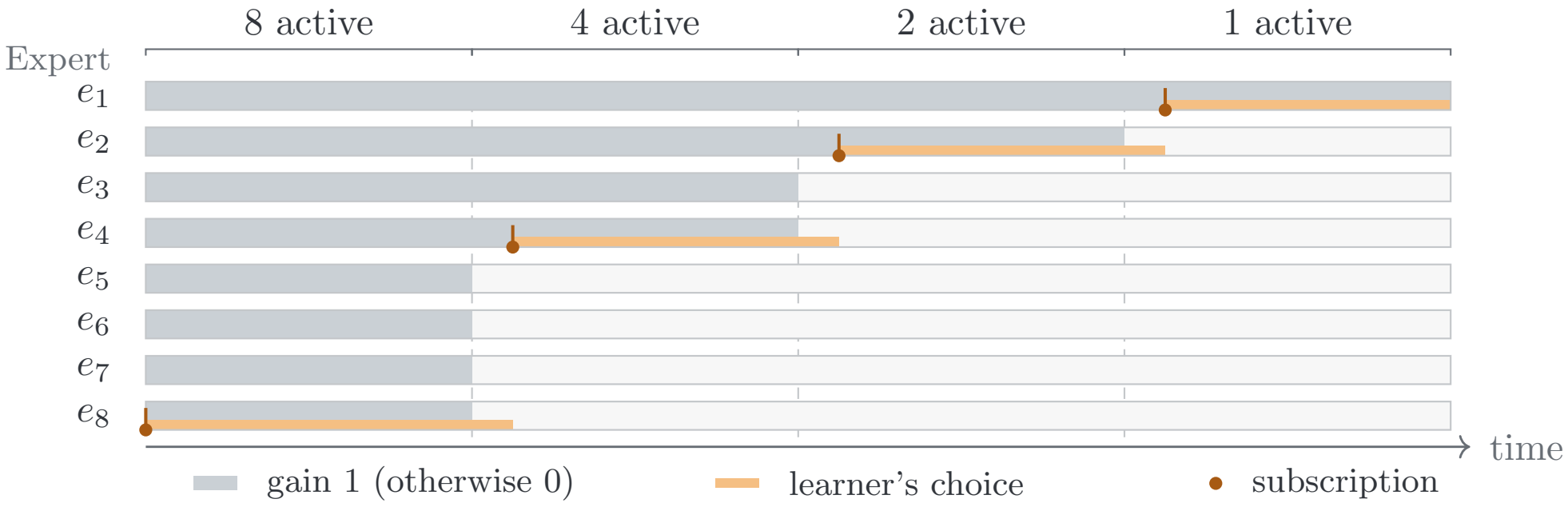
\begin{figure}[htb]
\centering
\scalebox{0.9}{
\begingroup
\definecolor{rhInk}{HTML}{30343A}
\definecolor{rhMuted}{HTML}{686E75}
\definecolor{rhBase}{HTML}{F7F7F7}
\definecolor{rhGrid}{HTML}{C4C7CA}
\definecolor{rhActive}{HTML}{CAD0D5}
\definecolor{rhChoice}{HTML}{F5BF83}
\definecolor{rhDot}{HTML}{A75A13}
\begin{tikzpicture}[x=0.375cm,y=0.42cm,font=\small,text=rhInk]
  \foreach \a/\b/\n in {0/8/8,8/16/4,16/24/2,24/32/1} {
    \draw[rhMuted,line width=0.45pt] (\a,7.88) -- (\a,8.02) -- (\b,8.02) -- (\b,7.88);
    \node[anchor=south] at ({(\a+\b)/2},8.02) {$\n$ active};
  }
  \foreach \t in {8,16,24} {
    \draw[rhGrid,densely dashed,line width=0.45pt] (\t,-0.47) -- (\t,7.45);
  }
  \foreach \i in {1,...,8} {
    \pgfmathsetmacro{\row}{8-\i}
    \fill[rhBase] (0,{\row-0.31}) rectangle (32,{\row+0.31});
    \node[anchor=east] at (-0.48,\row) {$e_{\i}$};
  }
  \node[anchor=east,font=\footnotesize,text=rhMuted] at (-0.48,7.75) {Expert};
  \foreach \b/\i in {32/1,24/2,16/3,16/4,8/5,8/6,8/7,8/8} {
    \pgfmathsetmacro{\row}{8-\i}
    \fill[rhActive] (0,{\row-0.31}) rectangle (\b,{\row+0.31});
  }
  \foreach \a/\b/\i in {0/9/8,9/17/4,17/25/2,25/32/1} {
    \pgfmathsetmacro{\row}{8-\i}
    \fill[rhChoice] (\a,{\row-0.31}) rectangle (\b,{\row-0.10});
  }
  \foreach \i in {1,...,8} {
    \pgfmathsetmacro{\row}{8-\i}
    \draw[rhGrid,line width=0.45pt] (0,{\row-0.31}) rectangle (32,{\row+0.31});
  }
  \foreach \a/\b/\i in {0/9/8,9/17/4,17/25/2,25/32/1} {
    \pgfmathsetmacro{\row}{8-\i}
    \draw[rhDot,line width=0.85pt] (\a,{\row-0.31}) -- (\a,{\row+0.17});
    \fill[rhDot] (\a,{\row-0.31}) circle[radius=1.7pt];
  }
  \draw[rhMuted,->,line width=0.6pt] (0,-0.68) -- (32.48,-0.68);
  \node[anchor=west,text=rhMuted] at (32.59,-0.68) {time};
  \fill[rhActive] (1.17,-1.63) rectangle (2.24,-1.33);
  \node[anchor=west,font=\footnotesize] at (2.61,-1.48) {gain $1$ (otherwise $0$)};
  \fill[rhChoice] (13.97,-1.58) rectangle (15.04,-1.38);
  \node[anchor=west,font=\footnotesize] at (15.41,-1.48) {learner's choice};
  \fill[rhDot] (26.24,-1.48) circle[radius=1.7pt];
  \node[anchor=west,font=\footnotesize] at (26.77,-1.48) {subscription};
\end{tikzpicture}
\endgroup}
\caption{Repeated halving example.}
\label{fig:halving}
\end{figure}

\paragraph{Repeated halving.}
First, divide time into about $\log N$ equal blocks. Initially every expert gains $1$ in every round. At each block boundary, a randomly chosen half of the experts still gaining $1$ permanently switch to gain $0$; all these choices are fixed in advance (\cref{fig:halving}). An expert that survives to the end gains throughout. A simple strategy is to follow a surviving expert and, whenever it
stops gaining, subscribe to a uniformly chosen survivor. At each boundary the current expert is eliminated with probability $1/2$,
so this strategy uses $\Theta(\log N)$ subscriptions in expectation.
The key is that eliminated experts can be safely discarded: they can
never catch up with an expert that gains $1$ throughout. More generally,
the same randomized elimination principle gives $O(\log N)$ expected
subscriptions whenever a zero-loss expert exists. 
In general, however, an expert that performed poorly in the past may
later become the best, so permanent elimination is no longer safe.
This calls for a different strategy, as the next example illustrates.

\begin{figure}[htb]
\centering
\scalebox{0.9}{
\begingroup
\definecolor{dbInk}{HTML}{30343A}
\definecolor{dbMuted}{HTML}{686E75}
\definecolor{dbBase}{HTML}{F7F7F7}
\definecolor{dbGrid}{HTML}{C4C7CA}
\definecolor{dbActive}{HTML}{CAD0D5}
\definecolor{dbChoice}{HTML}{F5BF83}
\definecolor{dbDot}{HTML}{A75A13}
\begin{tikzpicture}[x=0.40cm,y=0.42cm,font=\small,text=dbInk]
  \foreach \a/\b/\j in {0/5/1,5/7/2,7/15/3,15/18/4,18/30/5} {
    \draw[dbMuted,line width=0.45pt] (\a,5.88) -- (\a,6.02) -- (\b,6.02) -- (\b,5.88);
    \node[anchor=south] at ({(\a+\b)/2},6.02) {$B_{\j}$};
  }
  \foreach \t in {5,7,15,18} {
    \draw[dbGrid,densely dashed,line width=0.45pt] (\t,-0.47) -- (\t,5.45);
  }
  \foreach \i in {0,...,5} {
    \pgfmathsetmacro{\row}{5-\i}
    \fill[dbBase] (0,{\row-0.31}) rectangle (30,{\row+0.31});
    \node[anchor=east] at (-0.45,\row) {$e_{\i}$};
  }
  \node[anchor=east,font=\footnotesize,text=dbMuted] at (-0.45,5.75) {Expert};
  \foreach \a/\b/\i in {0/5/1,5/7/2,7/15/3,15/18/4,18/30/5} {
    \pgfmathsetmacro{\row}{5-\i}
    \fill[dbActive] (\a,{\row-0.31}) rectangle (\b,{\row+0.31});
  }
  \foreach \a/\b/\i in {0/1/0,1/11/1,11/26/3,26/30/5} {
    \pgfmathsetmacro{\row}{5-\i}
    \fill[dbChoice] (\a,{\row-0.31}) rectangle (\b,{\row-0.10});
  }
  \foreach \i in {0,...,5} {
    \pgfmathsetmacro{\row}{5-\i}
    \draw[dbGrid,line width=0.45pt] (0,{\row-0.31}) rectangle (30,{\row+0.31});
  }
  \foreach \a/\b/\i in {0/1/0,1/11/1,11/26/3,26/30/5} {
    \pgfmathsetmacro{\row}{5-\i}
    \draw[dbDot,line width=0.85pt] (\a,{\row-0.31}) -- (\a,{\row+0.17});
    \fill[dbDot] (\a,{\row-0.31}) circle[radius=1.7pt];
  }
  \draw[dbMuted,->,line width=0.55pt] (9.05,3) -- (7.24,3);
  \node[anchor=west,font=\footnotesize,text=dbMuted] at (9.15,3)
    {not subscribed};
  \draw[dbMuted,->,line width=0.55pt] (20.05,1) -- (18.24,1);
  \node[anchor=west,font=\footnotesize,text=dbMuted] at (20.15,1)
    {not subscribed};
  \draw[dbMuted,->,line width=0.6pt] (0,-0.68) -- (30.45,-0.68);
  \node[anchor=west,text=dbMuted] at (30.55,-0.68) {time};
  \fill[dbActive] (1.1,-1.63) rectangle (2.1,-1.33);
  \node[anchor=west,font=\footnotesize] at (2.45,-1.48) {gain $1$ (otherwise $0$)};
  \fill[dbChoice] (13.1,-1.58) rectangle (14.1,-1.38);
  \node[anchor=west,font=\footnotesize] at (14.45,-1.48) {learner's choice};
  \fill[dbDot] (24.6,-1.48) circle[radius=1.7pt];
  \node[anchor=west,font=\footnotesize] at (25.1,-1.48) {subscription};
\end{tikzpicture}
\endgroup}
\caption{Disjoint blocks example.}
\label{fig:staircase}
\end{figure}
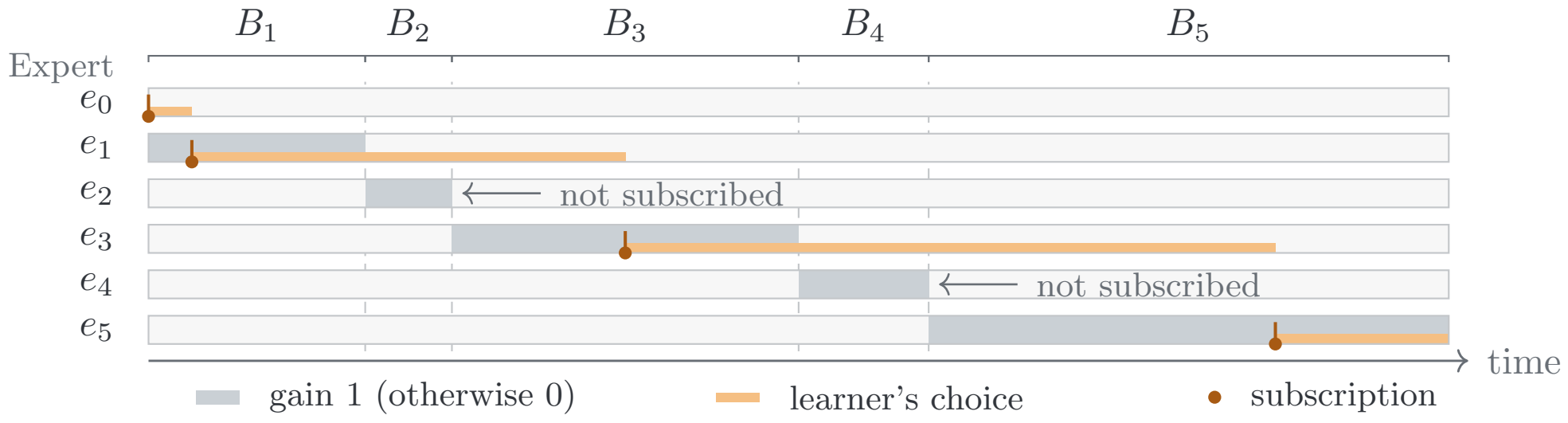

\paragraph{Disjoint blocks.}
Now suppose that in each block a different expert gains $1$ per round and all other experts gain $0$. The block lengths may vary and are unknown to the learner. Subscribing to every newly active expert within $\Ot(\sqrt T)$ rounds can require $\Omt(\sqrt T)$ subscriptions when blocks last just longer than this response time, provided there are enough experts. \\ Yet responding so quickly can be wasteful: gains collected in earlier
blocks give the learner a head start over each newly active expert, allowing it
to wait before subscribing. If the expert stops gaining before erasing
this head start, the learner may avoid the subscription altogether.
The difficulty is that the learner does not know whether the expert
will stop soon or continue gaining for the rest of the horizon. \\ A fixed waiting threshold creates another difficulty: the adversary can arrange for a block to end just after the learner subscribes, causing it to acquire a new expert while collecting almost no additional gain. This motivates randomizing the subscription threshold, so that an oblivious adversary cannot reliably align block endings with subscription times. The aim is to capture part of an
expert's continued rise and use the resulting gains to justify longer
delays before later subscriptions  (\cref{fig:staircase}).

We next formalize this principle and explain how it leads to a
polylogarithmic bound on the total number of subscriptions.

\subsection{Advantage as a budget}\label{sec:overview-budget}

We call the cumulative gain of an algorithm minus that of an expert its \emph{advantage} over that expert. This advantage gives the learner room to delay new subscriptions: if it is ahead of an expert by $L$, that expert must gain $L$ relative to the learner before erasing its lead. In the disjoint-block example, each successful subscription adds to the advantage over the experts that have yet to rise, allowing longer waits before later subscriptions.

Advantage thus acts as a budget for delaying subscriptions. An expert that stops gaining before exhausting this budget can be ignored; joining an expert whose rise continues can build additional advantage over the experts it outperforms. The challenge is to turn these opportunities into a bound on the total number of subscriptions.

This suggests an idealized doubling strategy. Suppose the learner is ahead of every expert by about $L$. It can afford to wait until an expert has gained $\Omt(L)$ relative to its current strategy, then subscribe in the hope of \emph{harvesting} part of that expert’s further rise. If $\Ot(1)$ such subscriptions generated enough progress to double the advantage, the learner could then afford to wait twice as long before subscribing again. Only logarithmically many doublings are possible over the horizon, suggesting a polylogarithmic subscription bound. To initialize this accounting, we give the learner a fictitious head start of $\Ot(\sqrt T)$; this initial credit accounts for the allowed regret.



Turning this plan into an algorithm that works against every oblivious adversary requires overcoming three difficulties.
\begin{itemize}
\item \emph{Timing.} A harvest succeeds only if the expert keeps rising after the subscription. A rule that subscribes to an expert as soon as its lead reaches a fixed value is defeated by an adversary that stops the rise of every expert at exactly that value, so that every subscription is wasted. We subscribe at a random level instead, drawn from a carefully chosen distribution (\cref{sec:overview-harvest}).
\item \emph{Interference.} While the algorithm waits for a newly subscribed expert to rise further, a different expert may rise quickly. We handle this by recursion: a recursive call can respond to this second expert while continuing to
track the first (\cref{sec:overview-harvest}).
\item \emph{Measuring progress.}  The learner need not build an advantage over every expert. In the halving example, even an algorithm that always follows a surviving expert never gets ahead of the best one. Nevertheless, it pulls ahead of an increasing fraction of the experts. Thus the minimum advantage is a poor measure of progress.
We therefore use a soft
minimum of the advantages, which can increase as fewer experts keep
pace with the learner, even when the minimum stays fixed
(\cref{sec:overview-outer}).

\end{itemize}
We begin with a high-level overview of our algorithm, then we describe the procedures and their analyses in detail.

\subsection{High-level algorithmic structure}\label{sec:overview-structure}

The algorithm has three components: an outer loop, \textsc{BoostAdvantage},
and \textsc{HarvestGain}.

\paragraph{The outer loop: doubling the potential targets.}
Our analysis tracks a potential that summarizes the learner's
advantage over the experts. At each target $L$, the outer loop runs
polylogarithmically many epochs of \textsc{BoostAdvantage} to raise
the potential before doubling $L$.

\paragraph{BoostAdvantage: constructing the baseline.}
Each epoch samples and subscribes to polylogarithmically many experts
from the current Hedge distribution, which favors experts with larger
cumulative gains. It runs Hedge on this sample as a baseline $\Bb$,
then uses \textsc{HarvestGain} to gain a surplus over $\Bb$ and
increase the potential.

\begingroup
\algtext*{EndFor}
\algtext*{EndProcedure}

\begin{algorithm}[!ht]
\caption{Main Algorithm (sketch)}
\label{alg:overview-main}
\begin{algorithmic}[1]
\Procedure{Main}{$T$}
  \For{each prescribed scale $L=L_0,2L_0,4L_0,\ldots$}
    \For{$\Ot(1)$ epochs}
      \State \Call{BoostAdvantage}{$L$}
      \State \textbf{if} the horizon is reached
             \textbf{then return}.
    \EndFor
  \EndFor
\EndProcedure
\end{algorithmic}
\end{algorithm}

\begin{algorithm}[!ht]
\caption{\textsc{BoostAdvantage} (sketch)}
\label{alg:overview-boost}
\begin{algorithmic}[1]
\Procedure{BoostAdvantage}{$L$}
  \State Sample and subscribe to $\Ot(1)$ experts
         from the current Hedge distribution: $\Dd(i)
 \propto e^{\eta \sum_{j \le t} g^i_j}$
  \State Let $\Bb$ be Hedge on the sampled experts.
  \State Run \textsc{HarvestGain} against $\Bb$ with
         harvest scale $\ell=\Tht(L)$ and the remaining horizon.
\EndProcedure
\end{algorithmic}
\end{algorithm}
\begingroup
\algtext*{EndFor}

\endgroup

\paragraph{HarvestGain: gaining on the baseline.}
The harvesting procedure selectively subscribes to experts that
rise above $\Bb$, using at most $O(\log T)$ additional subscriptions.
It exploits their continued rise while limiting both its loss
relative to $\Bb$ and the lead of any expert over the learner.
If the horizon ends first, these safety guarantees preserve the regret bound.

The polylogarithmic number of epochs and subscriptions per epoch
yields $\Ot(1)$ subscriptions in total.

We analyze the outer loop and \textsc{BoostAdvantage} in
\cref{sec:overview-outer}, then describe \textsc{HarvestGain}
in \cref{sec:overview-harvest}.

\subsection{The outer loop and \textsc{BoostAdvantage}}\label{sec:overview-outer}
We now explain why gaining on the sampled baseline increases the
potential, and how this progress justifies the prescribed scale
schedule.

\paragraph{Setup and notation.}
We write $G^i_t=\sum_{u\le t}g^i_u$ (resp. $G^\Aa_t$) for the cumulative gains of expert $i$ (resp. an algorithm $\Aa$) up to time $t$, and $G^i_{(u,t]}=G^i_t-G^i_u$ for the gain over an interval, with the same interval notation for algorithms and baseline gain functions. For convenience, we allow an algorithm to play a distribution over its subscribed experts and credit it with the corresponding weighted average gain. Sampling an expert from each such distribution gives an algorithm with the same expected regret and no additional subscriptions. 

\paragraph{Shifted advantages and the potential.}
We give the algorithm a fictitious head start of $L_0=\Ot(\sqrt T)$ over every expert, and consider the \emph{shifted advantages} $a^i_t=L_0+G^\Aa_t-G^i_t$. If they all remain nonnegative, then the regret is at most $L_0$. We measure progress by the \emph{potential}
\[
S_t=-\frac1\eta\ln\sum_i e^{-\eta a^i_t},
\]
which is the softmin of the shifted advantages with learning rate $\eta=\Tht(1/L)$, where $L$ is the current scale of the shifted advantages. It satisfies
\begin{equation}\label{eq:overview-sandwich}
\min_ia^i_t-\frac{\ln N}\eta\le S_t\le\min_ia^i_t.
\end{equation}
The potential can record progress even when the minimum shifted advantage remains unchanged. In the halving example, an idealized learner that always follows a surviving expert keeps its minimum shifted advantage at $L_0$. Nevertheless, after each halving, once the newly eliminated experts trail the survivors by $\Omega(1/\eta)$, the exponential sum decreases by a constant factor, increasing the potential by $\Omega(1/\eta)$.

\paragraph{Outer loop and scales.}
The algorithm proceeds through $O(\log T)$ scales
$L=L_0,2L_0,4L_0,\ldots$. At scale $L$, the goal is to raise the
potential to at least $2L$. To this end,
the algorithm runs \textsc{BoostAdvantage} once per epoch, for a
prescribed polylogarithmic number of epochs.


\paragraph{\textsc{BoostAdvantage}.}
An epoch beginning at time $t_0$ consists of two steps.
\begin{enumerate}
\item \emph{Construct the sampled baseline.}
Sample a multiset $I$ of $m=\Ot(1)$ experts independently from
\[
\Dd(i)
=\frac{e^{-\eta a^i_{t_0}}}{\sum_j e^{-\eta a^j_{t_0}}}
=\frac{e^{\eta G^i_{t_0}}}{\sum_j e^{\eta G^j_{t_0}}},
\]
the Hedge distribution with learning rate $\eta$, and subscribe
to the sampled experts. Let $\Bb$ be Hedge on $I$, with its
learning rate chosen to guarantee $\Ot(\sqrt T)$ regret
against the best expert in $I$ throughout the epoch.

\item \emph{Harvest additional gain.}
Run $\HG(\ell,T-t_0,\Bb)$ with harvest scale $\ell=\Tht(L)$,
chosen so that no expert gains more than $1/\eta$ on the
learner during the epoch. The epoch ends when the subroutine
stops or the horizon is reached.
\end{enumerate}

We next show
how a surplus over $\Bb$, together with a bound on every expert's
lead over the learner, produces an increase in the potential.

\paragraph{From baseline gain to potential growth.}
In the rest of this subsection we fix an epoch and the current time $t$, and we write $\Delta X$ for the change of a quantity $X$ since the start of the epoch; for example, $\Delta G^i=G^i_{(t_0,t]}$ and $\Delta S=S_t-S_{t_0}$. By the definitions of $S_t$ and $\Dd$, and since $\Delta a^i=\Delta G^\Aa-\Delta G^i$, we have
\begin{equation}\label{eq:overview-identity}
\begin{aligned}
e^{-\eta\Delta S}
&=\frac{e^{-\eta S_t}}{e^{-\eta S_{t_0}}}
=\frac{\sum_i e^{-\eta a^i_t}}{\sum_j e^{-\eta a^j_{t_0}}}\\
&=\sum_i\frac{e^{-\eta a^i_{t_0}}}{\sum_j e^{-\eta a^j_{t_0}}}e^{-\eta(a^i_t-a^i_{t_0})}\\
&=\sum_i\Dd(i)e^{-\eta\Delta a^i}
=\sum_i\Dd(i)e^{\eta(\Delta G^i-\Delta G^\Aa)}.
\end{aligned}
\end{equation}
This identity suggests two complementary requirements:
the learner should outperform most experts under $\Dd$,
and no remaining expert should gain too much on it.
The sampled baseline addresses the first requirement;
the harvesting bound addresses the second.

The sample represents $\Dd$ well. Let $J_t$ be the set of experts $i$ with $\Delta G^i$ larger than that of every sampled expert, and let $q=\Dd(J_t)$ be its mass under $\Dd$. Since the adversary is oblivious, the gains after time $t_0$ are independent of the sample, so $q=\Ot(1/m)$ with high probability. Since Hedge on the sample is within $\Ot(\sqrt T)$ of the best expert in $I$, every expert $i\notin J_t$ satisfies $\Delta G^i\le\Delta G^\Bb+\Ot(\sqrt T)$.

The baseline gives no control over the experts in $J_t$, and one of them could rise far above the algorithm and dominate the sum in \eqref{eq:overview-identity}. This is why we need the harvesting subroutine to provide a bound: if no expert gains more than $1/\eta$ on the algorithm during the epoch, then each expert $i\in J_t$ contributes at most $e\cdot\Dd(i)$ to \eqref{eq:overview-identity}. Splitting the sum into the experts outside and inside $J_t$, we obtain
\begin{equation}\label{eq:overview-split}
e^{-\eta\Delta S}\le e^{\eta(\Delta G^\Bb-\Delta G^\Aa+\Ot(\sqrt T))}+eq.
\end{equation}
Thus, a sufficient surplus over the baseline increases the
potential: it must absorb both the Hedge error and the
contribution of experts missed by the sample.

\paragraph{What we need from the harvesting subroutine.}
The guarantees of the harvesting subroutine are as follows. Here $\al=\Tht(1)$ is a parameter of the subroutine, so that the size $\al\ell$ of a harvest is within a polylogarithmic factor of the harvest scale.

\begin{prop}[Informal version of \cref{prop:main}]\label{prop:overview-harvest}
Let $\Bb$ be a baseline algorithm, $\twT\le T$ a horizon, and $\ell$ a harvest scale with $\al\ell\ge1$. There is an algorithm $\Aa=\HG(\ell,\twT,\Bb)$, which may stop at a time of its choosing, with the following properties.
\begin{enumerate}[label=(\roman*)]
\item\label{item:overview-cap} \emph{Regret bound:} until $\Aa$ stops, no expert gains more than $\Ot(\ell)$ on it.
\item\label{item:overview-gain} \emph{Gain:} except with probability at most a sufficiently small constant, if $\Aa$ stops, then it has gained at least $\al\ell-O(\sqrt\twT)$ over $\Bb$.
\item\label{item:overview-safety} \emph{Baseline safety:} at all times, $\Aa$ has lost at most $O(\sqrt\twT)$ to $\Bb$.
\item\label{item:overview-subs} \emph{Few subscriptions:} $\Aa$ subscribes to at most $\log\twT$ experts other than those used by $\Bb$.
\end{enumerate}
\end{prop}

\paragraph{Putting the guarantees together.}
The sampling argument turns successful harvests into growth of
the potential, while the safety guarantees limit any decrease
during unsuccessful attempts or a final unfinished epoch.
Together, these properties ensure that, with high probability,
the prescribed epochs accumulate enough progress to advance
through the scales while keeping the potential positive
throughout the game.

Positivity of the potential gives regret at most
$L_0=\Ot(\sqrt T)$. Since each epoch uses only polylogarithmically
many subscriptions, and there are polylogarithmically many epochs
and scales, the total number of subscriptions is $\Ot(1)$.



\subsection{HarvestGain: hedged bets on rising experts}\label{sec:overview-harvest}

Within an epoch, \HG{} has a simple job (\cref{prop:overview-harvest}): collect
one \emph{harvest}, a gain of about $\al\ell$ over the baseline $\Bb$, while doing
no harm in the meantime, that is, without falling behind $\Bb$ and without
letting any expert get far ahead of the learner. Once a harvest is collected,
\HG{} stops, the epoch ends, and the outer loop draws a fresh baseline. We
ignore Hedge errors throughout; they are of order $\sqrt{\twT}$, which the head
start makes much smaller than a harvest.

\paragraph{A hedged bet.}
Gains are measured from the start of the run, and the \emph{lead} of an expert is
its gain minus that of~$\Bb$. Each expert $i$ draws a random threshold
$r_i\al\ell$ among the levels $\al\ell,2\al\ell,\ldots,\ell$. The run follows
$\Bb$ until some expert $i^*$ reaches its threshold, then subscribes to $i^*$ and
switches to $\Hedge(\Bb,i^*)$, the two-expert Hedge algorithm over $\Bb$ and
$i^*$. Think of this as a hedged bet on $i^*$: Hedge keeps up with $\Bb$, so the
run loses nothing if $i^*$ stalls, and it keeps up with $i^*$, so the run shares
in any further rise. The bet is settled in one of two ways
(\cref{fig:harvest-one}). If the lead of $i^*$ climbs one more level, the bet has
succeeded, the run has gained about $\al\ell$ over $\Bb$, and it stops. If a window of
about $\twT/2$ rounds passes first, the bet has failed, and the run stops without
gain. If no expert reaches its threshold, the run follows $\Bb$ to the end
without stopping.

\begin{figure}[!b]
\centering
\begin{tikzpicture}
\providecommand{\expofigdata}{figures/data}%
\input{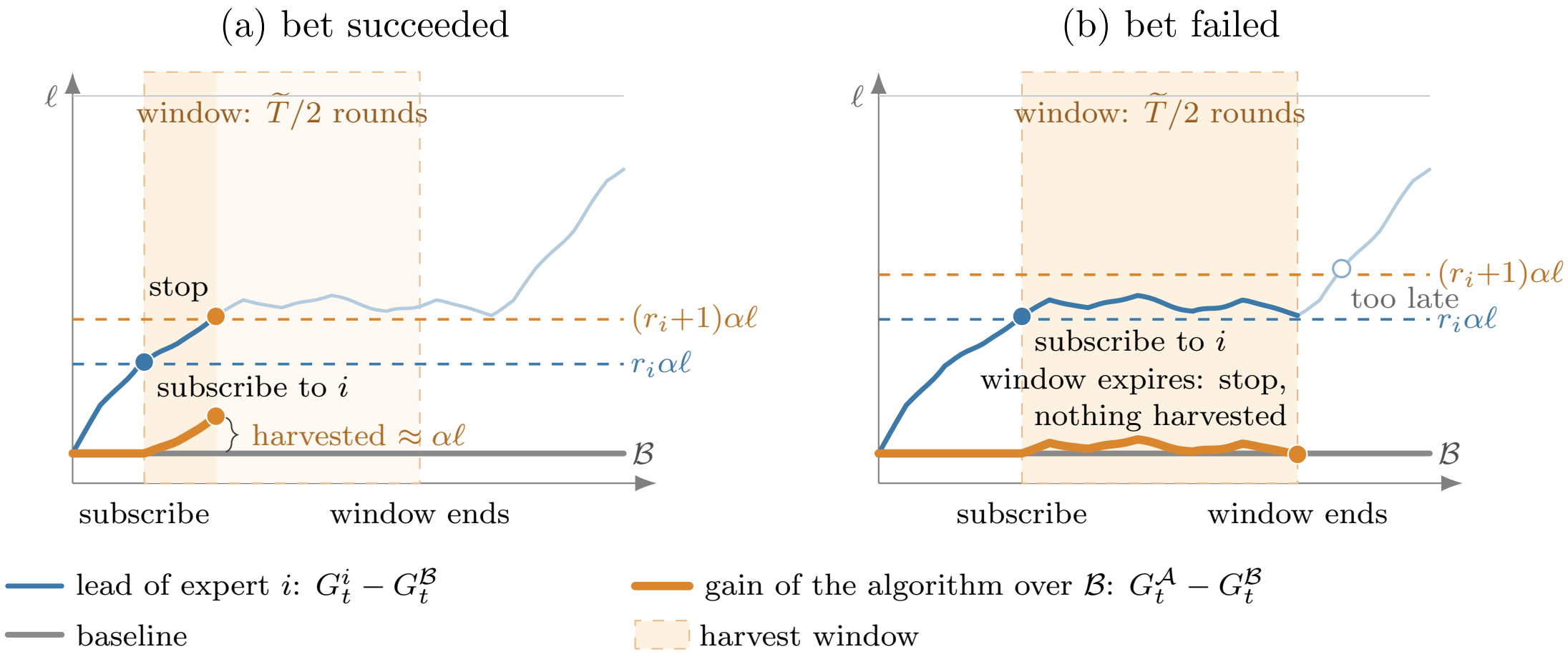}%
\pgfmathsetmacro\hoWeg{\hoTsg+\hoTpg}
\pgfmathsetmacro\hoWmg{(\hoTsg+\hoWeg)/2}%
\pgfmathsetmacro\hoWeb{\hoTsb+\hoTpb}
\pgfmathsetmacro\hoWmb{(\hoTsb+\hoWeb)/2}%
\pgfmathsetmacro\hoLg{\hoRg*\hoU}\pgfmathsetmacro\hoLgn{(\hoRg+1)*\hoU}%
\pgfmathsetmacro\hoLb{\hoRb*\hoU}\pgfmathsetmacro\hoLbn{(\hoRb+1)*\hoU}%
\def\hoYmin{-2}\def\hoYmax{25.6}%
\newcommand\hoLevels{%
  \draw[level line] (axis cs:0,8*\hoU) -- (axis cs:100,8*\hoU);%
  \node[level label,anchor=east] at (axis cs:0,8*\hoU) {$\ell$};}%
\pgfplotsset{harvest one/.style={expo plot,
  scale only axis, width=5.4cm, height=3.8cm,
  xmin=0, xmax=106, ymin=\hoYmin, ymax=\hoYmax,
  ytick=\empty, xtick style={draw=none},
  xticklabel style={font=\scriptsize,yshift=1pt},
  title style={font=\small,yshift=-3pt},
  }}
\tikzset{
  thr line/.style={ExpA,dashed,line width=0.7pt},
  stop line/.style={AlgCol,dashed,line width=0.7pt},
  unused window/.style={fill=WinCol!45,draw=AlgCol!55,dashed},
  faded path/.style={ExpA!38,line width=0.9pt,line join=round},
}
\begin{axis}[harvest one, name=pa,
  title={(a) bet succeeded},
  xtick={\hoTsg,\hoWeg}, xticklabels={subscribe,window ends}]
  \fill[unused window,draw=none] (axis cs:\hoStopg,\hoYmin) rectangle (axis cs:\hoWeg,\hoYmax);
  \fill[harvest window,draw=none] (axis cs:\hoTsg,\hoYmin) rectangle (axis cs:\hoStopg,\hoYmax);
  \draw[AlgCol!55,dashed] (axis cs:\hoTsg,\hoYmin) rectangle (axis cs:\hoWeg,\hoYmax);
  \node[small label,anchor=north,align=center,text=AlgCol!70!black,yshift=-1.5pt] at (axis cs:\hoWmg,\hoYmax)
    {window: $\twT/2$ rounds};
  \hoLevels
  \draw[thr line] (axis cs:0,\hoLg) -- (axis cs:100,\hoLg)
    node[right,small label,text=ExpA,inner sep=1.5pt] {$r_i\alpha\ell$};
  \draw[stop line] (axis cs:0,\hoLgn) -- (axis cs:100,\hoLgn)
    node[right,small label,text=AlgCol!85!black,inner sep=1.5pt] {$(r_i{+}1)\alpha\ell$};
  \draw[baseline path] (axis cs:0,0) -- (axis cs:100,0)
    node[right,small label,text=black!70,inner sep=1.5pt] {$\Bb$};
  \addplot[faded path,restrict x to domain=\hoStopg:100] table[x=t,y=X] {\expofigdata/harvest-one-path.dat};
  \addplot[expert path,ExpA,restrict x to domain=0:\hoStopg] table[x=t,y=X] {\expofigdata/harvest-one-path.dat};
  \addplot[alg path] table[x=t,y=A] {\expofigdata/harvest-one-alg-good.dat};
  \node[event dot=ExpA] at (axis cs:\hoTsg,\hoXtsg) {};
  \node[small label,anchor=north west,inner sep=1pt] at (axis cs:\hoTsg+1.5,\hoXtsg-0.6) {subscribe to $i$};
  \node[event dot=AlgCol] at (axis cs:\hoStopg,\hoXstopg) {};
  \node[small label,anchor=south east,inner sep=1pt] at (axis cs:\hoStopg-0.5,\hoXstopg+0.7) {stop};
  \node[event dot=AlgCol] at (axis cs:\hoStopg,\hoHg) {};
  \draw[decorate,decoration={brace,amplitude=3pt,mirror},black!75]
    (axis cs:\hoStopg+1.8,0.1) -- (axis cs:\hoStopg+1.8,\hoHg-0.1)
    node[midway,right=3pt,small label,text=AlgCol!80!black] {harvested $\approx\alpha\ell$};
\end{axis}
\begin{axis}[harvest one, name=pb, xshift=7.45cm,
  title={(b) bet failed},
  xtick={\hoTsb,\hoWeb}, xticklabels={subscribe,window ends}]
  \fill[harvest window] (axis cs:\hoTsb,\hoYmin) rectangle (axis cs:\hoWeb,\hoYmax);
  \node[small label,anchor=north,align=center,text=AlgCol!70!black,yshift=-1.5pt] at (axis cs:\hoWmb,\hoYmax)
    {window: $\twT/2$ rounds};
  \hoLevels
  \draw[thr line] (axis cs:0,\hoLb) -- (axis cs:100,\hoLb)
    node[right,small label,text=ExpA,inner sep=1.5pt] {$r_i\alpha\ell$};
  \draw[stop line] (axis cs:0,\hoLbn) -- (axis cs:100,\hoLbn)
    node[right,small label,text=AlgCol!85!black,inner sep=1.5pt] {$(r_i{+}1)\alpha\ell$};
  \draw[baseline path] (axis cs:0,0) -- (axis cs:100,0)
    node[right,small label,text=black!70,inner sep=1.5pt] {$\Bb$};
  \addplot[faded path,restrict x to domain=\hoStopb:100] table[x=t,y=X] {\expofigdata/harvest-one-path.dat};
  \addplot[expert path,ExpA,restrict x to domain=0:\hoStopb] table[x=t,y=X] {\expofigdata/harvest-one-path.dat};
  \addplot[alg path] table[x=t,y=A] {\expofigdata/harvest-one-alg-bad.dat};
  \node[event dot=ExpA] at (axis cs:\hoTsb,\hoXtsb) {};
  \node[small label,anchor=north west,inner sep=1pt] at (axis cs:\hoTsb+1.5,\hoXtsb-0.6) {subscribe to $i$};
  \node[event dot=AlgCol] at (axis cs:\hoStopb,\hoHb) {};
  \node[small label,anchor=south east,align=right,inner sep=1pt] at (axis cs:\hoStopb-1,1.2)
    {window expires: stop,\\nothing harvested};
  \node[circle,draw=ExpA!60,fill=white,line width=0.6pt,inner sep=0pt,minimum size=4.5pt]
    at (axis cs:\hoTnext,\hoXnext) {};
  \node[small label,anchor=north west,inner sep=1pt,text=black!60] at (axis cs:\hoTnext+0.8,\hoXnext-0.9)
    {too late};
\end{axis}
\begin{scope}[yshift=-0.95cm,every node/.style={small label,anchor=west,inner sep=1pt,text=black}]
  \draw[expert path,ExpA] (-0.6,0) -- ++(0.5,0) node[right=2pt] {lead of expert $i$: $G^i_t-G^{\Bb}_t$};
  \draw[alg path] (5.2,0) -- ++(0.5,0) node[right=2pt] {gain of the algorithm over $\Bb$: $G^{\Aa}_t-G^{\Bb}_t$};
  \draw[baseline path] (-0.6,-0.45) -- ++(0.5,0) node[right=2pt] {baseline};
  \fill[harvest window] (5.2,-0.58) rectangle ++(0.5,0.26);
  \node at (5.75,-0.45) {harvest window};
\end{scope}
\end{tikzpicture}%
\caption{The panels use the same expert path and different thresholds.}
\label{fig:harvest-one}
\end{figure}

This can fail in two ways: $i^*$ may stall just after the subscription,
or another expert may rise far ahead during the window. We describe
how to handle each of these.

\paragraph{Defeating stalls: random thresholds.}
With a fixed threshold, the adversary could make every expert stall exactly
there. But the adversary is oblivious, so each expert's path is fixed in
advance, and only a couple of its levels are followed by a stall longer than the
window; call these levels \emph{bad}. A bet placed at a good level always
succeeds, so for a single expert it suffices to spread the threshold over many
levels.

With many experts, a union bound over their bad levels would grow with $N$, and
picking thresholds from the uniform distribution indeed fails: if every expert rises by one level and then
stalls, some expert is likely to draw the lowest level. Instead, we draw the
thresholds independently from the distribution
\[
\Pr[r_i\le j]=p^{1/\al-j},\qquad j=1,\ldots,1/\al,
\]
where $p$ is close to $1$. At every level except the lowest, the probability of
choosing that level is only a $1-p$ fraction of the probability of choosing that
level or below. Since a lower threshold only helps an expert win the race for
the subscription, each such bad level receives only a small fraction of its
expert's chance of winning. These
chances sum to at most one, so a bet lands on a bad level with small
probability, however many experts compete. The probability that any expert
draws the lowest level is negligible for our choice of parameters.

\paragraph{Defeating interference: recursion.}
During the window, $\Hedge(\Bb,i^*)$ ignores all other experts. If another
expert $k$ rises far above both $\Bb$ and $i^*$ (\cref{fig:conflict}(a)),
continuing would let $k$ get far ahead and violate the bound, while stopping would
forfeit the bet, and the adversary could force this after every subscription.
To gain over $\Bb'=\Hedge(\Bb,i^*)$ while keeping other experts from
getting far ahead, we run \HG{} recursively with this baseline and
the window as its horizon. The inner run
keeps every expert close to $\Bb'$ and, if $k$ keeps rising, bets on $k$ in turn
(\cref{fig:conflict}(b)). The outer run now succeeds in either of two ways. If $i^*$
climbs another level, $\Bb'$ captures the gain, and the inner run, which never
falls behind $\Bb'$, keeps it. If the inner bet succeeds, its gain over $\Bb'$ is
also a gain over $\Bb$, since $\Bb'$ keeps up with $\Bb$.

\begin{figure}[!htb]
\centering
\input{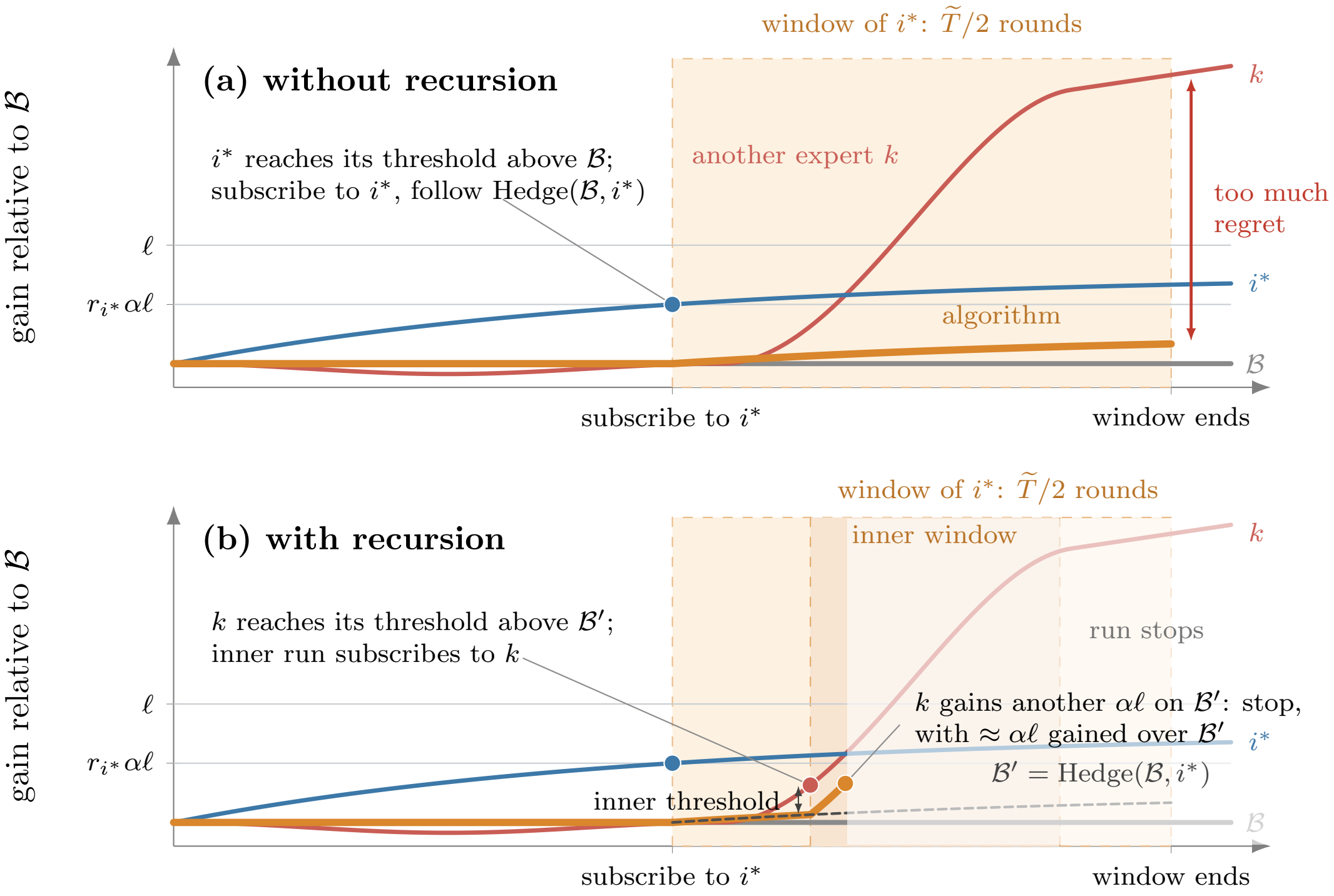}
\begin{tikzpicture}
  \pgfplotsset{conflict panel/.style={expo plot, no marks, scale only axis,
      width=11.6cm, height=3.6cm, xmin=0, xmax=11, ymin=-0.8, ymax=10.7,
      ytick={2,4},
      yticklabels={$r_{i^*}\alpha\ell$,$\ell$},
      xtick={5,10}, xticklabels={subscribe to $i^*$,window ends},
      ylabel={gain relative to $\Bb$},
      ylabel style={at={(axis description cs:-0.115,0.5)}},
      yticklabel style={font=\scriptsize}}}
  \begin{axis}[conflict panel, at={(0,4.85cm)}]
    \draw[harvest window] (axis cs:5,-0.8) rectangle (axis cs:10,10.3);
    \pgfplotsinvokeforeach{2,4}{
      \draw[level line] (axis cs:0,#1) -- (axis cs:10.6,#1);}
    \draw[baseline path] (axis cs:0,0) -- (axis cs:10.6,0)
      node[anchor=west,small label,text=BaseCol] {$\Bb$};
    \addplot[expert path,ExpB] table[x=t,y=y] {figures/data/conflict-j.dat};
    \addplot[expert path,ExpA] table[x=t,y=y] {figures/data/conflict-istar.dat};
    \addplot[alg path] coordinates {(0,0) (5,0)};
    \addplot[alg path] table[x=t,y=y] {figures/data/conflict-alg-a.dat};
    \node[event dot=ExpA] (tstar) at (axis cs:5,2) {};
    \node[font=\small\bfseries,anchor=north west] at (axis cs:0.15,10.5)
      {(a) without recursion};
    \node[small label,anchor=south,text=AlgCol!85!black] at (axis cs:7.5,10.55)
      {window of $i^*$: $\twT/2$ rounds};
    \node[small label,anchor=west,text=ExpA] at (axis cs:10.65,2.75) {$i^*$};
    \node[small label,anchor=west,text=ExpB] at (axis cs:10.65,9.8) {$k$};
    \node[small label,anchor=east,text=ExpB] at (axis cs:7.4,7.0)
      {another expert $k$};
    \node[small label,anchor=south,text=AlgCol!85!black] at (axis cs:8.3,0.75)
      {algorithm};
    \node[small label,anchor=west,align=left] (tl) at (axis cs:0.25,6.3)
      {$i^*$ reaches its threshold above $\Bb$;\\
       subscribe to $i^*$, follow $\Hedge(\Bb,i^*)$};
    \draw[black!45,thin] (axis cs:3.3,5.55) -- (tstar);
    \draw[{Latex[length=1.4mm]}-{Latex[length=1.4mm]},BadCol,line width=0.9pt]
      (axis cs:10.2,\cfAend+0.08) -- (axis cs:10.2,\cfJend-0.1);
    \node[small label,anchor=west,align=left,text=BadCol] at (axis cs:10.3,5.2)
      {too much\\regret};
  \end{axis}
  \begin{axis}[conflict panel, at={(0,0)}]
    \draw[harvest window] (axis cs:5,-0.8) rectangle (axis cs:10,10.3);
    \fill[AlgCol!22] (axis cs:\cfTtwo,-0.8) rectangle (axis cs:\cfTinner,10.3);
    \draw[AlgCol!70,dashed] (axis cs:\cfTtwo,-0.8) -- (axis cs:\cfTtwo,10.3)
      (axis cs:\cfTinner,-0.8) -- (axis cs:\cfTinner,10.3);
    \pgfplotsinvokeforeach{2,4}{
      \draw[level line] (axis cs:0,#1) -- (axis cs:10.6,#1);}
    \draw[baseline path] (axis cs:0,0) -- (axis cs:10.6,0)
      node[anchor=west,small label,text=BaseCol] {$\Bb$};
    \addplot[expert path,ExpB] table[x=t,y=y] {figures/data/conflict-j.dat};
    \addplot[expert path,ExpA] table[x=t,y=y] {figures/data/conflict-istar.dat};
    \addplot[alg path] coordinates {(0,0) (5,0)};
    \addplot[alg path] table[x=t,y=y] {figures/data/conflict-alg-b.dat};
    \addplot[black!70,line width=0.8pt,dash pattern=on 2.5pt off 1.5pt]
      table[x=t,y=y] {figures/data/conflict-bprime.dat};
    \fill[white,opacity=0.62]
      (axis cs:\cfTthree+0.02,-0.75) rectangle (axis cs:10.98,10.25);
    \node[event dot=ExpA] at (axis cs:5,2) {};
    \node[event dot=ExpB] (t2) at (axis cs:\cfTtwo,\cfJtwo) {};
    \node[event dot=AlgCol] (t3) at (axis cs:\cfTthree,\cfAthree) {};
    \draw[{Latex[length=1.1mm]}-{Latex[length=1.1mm]},black!75]
      (axis cs:\cfTtwo-0.12,\cfBtwo+0.02) -- (axis cs:\cfTtwo-0.12,\cfJtwo-0.02);
    \node[small label,anchor=east] at (axis cs:\cfTtwo-0.17,0.74) {inner threshold};
    \node[font=\small\bfseries,anchor=north west] at (axis cs:0.15,10.5)
      {(b) with recursion};
    \node[small label,anchor=south east,text=AlgCol!85!black] at (axis cs:10,10.3)
      {window of $i^*$: $\twT/2$ rounds};
    \node[small label,text=AlgCol!85!black] at (axis cs:7.63,9.75)
      {inner window};
    \node[small label,anchor=west,text=ExpA] at (axis cs:10.65,2.75) {$i^*$};
    \node[small label,anchor=west,text=ExpB] at (axis cs:10.65,9.8) {$k$};
    \node[small label,anchor=south,text=black!75] at (axis cs:9.3,0.72)
      {$\Bb'=\Hedge(\Bb,i^*)$};
    \node[small label,anchor=west,align=left] at (axis cs:0.25,6.3)
      {$k$ reaches its threshold above $\Bb'$;\\
       inner run subscribes to $k$};
    \draw[black!45,thin] (axis cs:3.5,5.55) -- (t2);
    \node[small label,anchor=west,align=left] at (axis cs:7.3,3.5)
      {$k$ gains another $\alpha\ell$ on $\Bb'$: stop,\\
       with $\approx\alpha\ell$ gained over $\Bb'$};
    \draw[black!45,thin] (axis cs:7.28,3.3) -- (t3);
    \node[small label,anchor=west,align=left,text=black!55] at (axis cs:9.05,6.4)
      {run stops};
  \end{axis}
\end{tikzpicture}
\caption{Handling another rising expert by recursion.}
\label{fig:conflict}
\end{figure}

Unrolling the recursion gives a simple picture. With $\Bb_0=\Bb$, the algorithm
follows the nested Hedge $\Bb_d=\Hedge(\Bb_{d-1},i_d)$ over the experts
$i_1,\ldots,i_d$ it has bet on so far. Each open bet waits for its expert to
climb one more level over the baseline beneath it, within a window at most half
as long as the previous one, and \HG{} stops at the first bet that succeeds or the
first window that expires.

\paragraph{Putting it together.}
Since windows halve, at most $\log\twT$ bets are placed, each using one
subscription. Before its bet, each depth lets experts get at most about $\ell$
ahead of its baseline, so the bound is $O(\ell\log\twT)$, and the Hedge errors
shrink with the windows and sum to $O(\sqrt{\twT})$, which gives baseline safety.
Finally, a window expires before its bet succeeds only if the bet was placed at a
bad level, and each depth draws fresh thresholds, so a union bound over the
depths keeps the probability of stopping without a harvest small.

\subsection{Private online prediction via bounded subscriptions}\label{sec:overview-dp}
An algorithm with few subscriptions lends itself naturally to privacy, where
adjacent inputs differ in the gains of a single round, because it needs accurate
running totals only for the polylogarithmically many experts that it follows.
The outer loop needs no protection, since the number of epochs at each scale is
fixed in advance, and neither do the random thresholds, which are independent
of the data. Three parts of the algorithm do depend on the data: the experts
sampled in each epoch, the subscription and stopping decisions of
\textsc{HarvestGain}, and the predictions of the Hedge instances that the
algorithm follows. The first is already private by the exponential mechanism,
the second uses the sparse vector technique, and the third uses private Hedge,
built on the binary tree mechanism. Since there are only polylogarithmically
many such mechanisms, basic composition suffices. We now explain each part.

\paragraph{Sampling experts.}
At the start of each epoch, we sample from $\Dd(i)\propto e^{\eta G^i_{t_0}}$,
which is an instance of the exponential mechanism~\cite[Theorem~3.10]{DworkRoth14}.
Changing one round changes each score $G^i_{t_0}$ by at most~$1$, so each
sampled expert is an $O(\eta)$-differentially private output. Thus the sampling
rule needs no modification, and its privacy cost is controlled by the learning
rate.

\paragraph{Subscription and stopping decisions.}
Each run of \textsc{HarvestGain} performs two searches: one identifies both the
expert to subscribe to and the subscription time, and another detects when that
expert has risen enough to end the harvest. We run each search with the sparse
vector technique (\cref{lem:sparse-vector}), which finds the first threshold
crossing; its privacy cost does not grow with the number of unsuccessful tests,
allowing us to monitor all $N$ experts over many rounds. The main modification
is to give these tests bounded sensitivity. Instead of comparing expert gains
with the gain of the baseline, which can change by much more than $1$ when one
round changes, we use the largest gain among the sampled experts,
$G^*_t=\max_{j\in I}G^j_{(t_0,t]}$. For a fixed sample and interval, changing
one round changes each expert's gain and this maximum by at most $1$, so their
difference has sensitivity at most $2$.

\paragraph{Hedge predictions.}
The sampled baselines and the two-expert Hedge instances in the recursion run on
noisy prefix sums from the binary tree mechanism (\cref{lem:tree-aggregation}),
which gives private Hedge (\cref{lem:hedge-dp}). Their predictions are
postprocessing of these sums, so following them costs no additional privacy in
each round, and only the polylogarithmically many experts in these instances
need private running totals.

\paragraph{Privacy and regret.}
Basic adaptive composition accounts for the polylogarithmically
many samples, positive SVT answers, and gain sequences tracked
by the binary tree mechanism. By choosing the parameters appropriately, we get an $\eps$-DP algorithm that achieves expected regret
$\Ot(\sqrt T+1/\e)$ with polylogarithmically many subscriptions.

\section{Preliminaries}

All logarithms are base $2$ unless $\ln$ is written. As usual, $\Ot(\cdot)$ and $\Omt(\cdot)$ hide factors polylogarithmic in $N$ and $T$. Except in this section, we will assume that $T$ and $N$ are sufficiently large. The lemmas in this section hold for all positive integers $T$ and $N$. We sometimes omit floor and ceiling signs for readability where they do not materially affect the analysis.

\subsection{Problem setup}\label{sec:problem-setup}

The \emph{problem of oblivious-adversary predictions with expert advice} with $N$ experts and time horizon $T$ is as follows: every time step $t$, each expert $i$ has an unknown gain $g^i_t \in [0, 1]$, and we must pick some subscribed expert $i^*_t$, and receive gain $g^{i^*_t}_t$. We may subscribe to additional experts before choosing $i^*_t$. After we pick $i^*_t$, the gains of all the experts at time $t$ are revealed. The goal is to minimize regret against the best expert, which is defined as
\begin{equation*}
R = \p{\max_i \sum_{t=1}^T g^i_t} - \sum_{t=1}^T g^{i^*_t}_t.
\end{equation*}
Moreover, the adversary is \emph{oblivious}: the gains $g^i_t$ are fixed in advance, and cannot depend on our choices of $i^*_t$.

Throughout, we allow algorithms to predict a \emph{mix} of (subscribed) experts instead of having to itself pick a single expert at each time step. This does not change the expected regret, since the algorithm could have sampled from this mix. For high-probability bounds, the actual gain differs from its expectation under the chosen mixtures by at most $O(\sqrt{T\log T})$ with high probability, by Azuma--Hoeffding (\cref{lem:azuma-hoeffding}). This abstraction will be useful so that we can talk about deterministic guarantees of such algorithms. Subscription and stopping decisions use the mixed gains.

Let $g_t^\Aa$ denote the gain of an algorithm $\Aa$ at time $t$, taking the weighted average of the experts' gains when it predicts a mix. We write $G_t^i=\sum_{u=1}^t g_u^i$ and $G_t^\Aa=\sum_{u=1}^t g_u^\Aa$ for the cumulative gains of expert $i$ and algorithm $\Aa$, respectively. We write $G^i_{(u,t]}=G^i_t-G^i_u$ for the gain over an interval, and similarly for algorithms and baseline gain functions. The advantage of $\Aa$ over expert $i$ at time $t$ is $G_t^\Aa-G_t^i$, and similarly for the advantage between two algorithms.

\subsection{Basic tools}

\begin{lemma}[{Azuma--Hoeffding~\cite[Lemma~A.7]{CesaBianchiLugosi06}}] \label{lem:azuma-hoeffding}
Let $X_1,\ldots,X_n$ be random variables such that $a_t\le X_t\le b_t$ almost surely and
\[
\E[X_t\mid X_1,\ldots,X_{t-1}]\le\mu_t
\]
for every $t$. Then, for every $\lambda>0$,
\[
\Pr\left[\sum_{t=1}^nX_t\ge\sum_{t=1}^n\mu_t+\lambda\right]
\le\exp\!\left(-\frac{2\lambda^2}{\sum_{t=1}^n(b_t-a_t)^2}\right).
\]
The analogous lower-tail bound holds when the inequality on the conditional expectation is reversed.
\end{lemma}

\begin{lemma}[{Hedge algorithm (multiplicative weights)~\cite[Section~2]{FreundS97}}] \label{lem:hedge}
Consider the problem of predictions with expert advice with $N$ experts over a horizon of $T$ time steps. Then, there is an algorithm which achieves regret at most $2\sqrt{T\ln N}$ against all experts and all prefix times. Moreover, at each step, the prediction of the algorithm depends only on the differences between the cumulative gains of the experts so far, and the random tape of the algorithm.
\end{lemma}

\subsection{Differential privacy}

We use pure differential privacy and basic composition. A mechanism $\mathcal M$ is
$\e$-differentially private if, for adjacent inputs $x,x'$ and every
measurable event $V$, its output distributions satisfy
$\Pr[\mathcal M(x)\in V]\le e^\e\Pr[\mathcal M(x')\in V]$.
Postprocessing preserves privacy, and basic composition adds the privacy
parameters of the mechanisms being run~\cite{DworkRoth14}.

We write $\operatorname{Lap}(b)$ for the mean-zero Laplace distribution with scale $b$.

\begin{lemma}[{Tree-based aggregation for prefix sums~\cite[Lemma~3.3]{AgarwalS17}}]
\label{lem:tree-aggregation}
Consider a sequence $x_1, \dots, x_T \in [0,1]$. For any $\e_0>0$, there is an $\e_0$-differentially private algorithm that, at each time $1\le t\le T$, releases an estimate $\hat S_t$ of the prefix sum $S_t=\sum_{s=1}^{t-1}x_s$ using only $x_1,\dots,x_{t-1}$. The errors are identically distributed, each as a sum of at most $4\log T$ independent $\operatorname{Lap}(4\log T/\e_0)$ variables.
\end{lemma}

Combining the binary tree mechanism with Hedge, one gets the following result~\cite[Theorem~3.4 and Corollary~3.2]{AgarwalS17}:
\begin{lemma}[Private Hedge algorithm]\label{lem:hedge-dp}
Consider the problem of predictions with expert advice with $N$ experts over a horizon of $T$ time steps, and suppose we are given a privacy parameter $\e_0>0$. There is an algorithm $\Aa$ which accesses the gains only through independent copies of the prefix-sum mechanism of \cref{lem:tree-aggregation}, one per expert, each with privacy parameter $\e_0$. Each instance uses fresh randomness, independent of its input gain sequences and of the randomness of other instances. For every expert $i$ and every \emph{fixed} time $0\le t\le T$,
\begin{equation}\label{eq:hedge-dp-regret}
\E[G_t^i-G_t^\Aa]
\le2\sqrt{T\ln N}
+\frac{32\log^2 T\ln(32N\log T)}{\e_0}.
\end{equation}
(Consequently, the same bound holds for any random time $t$ that is independent of the randomness of $\Aa$.)
\end{lemma}
The cases $N=1$ and $\ln N>T$ follow by choosing a fixed expert. The fixed-prefix guarantee follows by setting all gains after time $t$ to zero while retaining the horizon $T$; the independent-random-time guarantee follows by conditioning on that time.

\begin{lemma}[{Sparse vector mechanism~\cite[Section~3.6]{DworkRoth14}}]
\label{lem:sparse-vector}
There is an algorithm which takes an input $x$, a privacy parameter $\e_{\rm sv}>0$, adaptively chosen real-valued queries $f_1,\dots,f_m$ of sensitivity at most $c>0$ (meaning $|f_j(x)-f_j(x')|\le c$ for adjacent inputs $x,x'$), and thresholds $\tau_1,\dots,\tau_m$, and after each query $f_j$, outputs a bit $b_j$, stopping whenever it outputs 1. The queries and thresholds may depend on the preceding outputs and on public randomness. For every $0<\beta<1$, with probability at least $1-\beta$ the following properties hold:
\begin{enumerate}
  \item If $b_j=0$, then $f_j(x)\le\tau_j+a$,
  \item If $b_j=1$, then $f_j(x)\ge\tau_j-a$,
\end{enumerate}
where
\[
a=\frac{8c}{\e_{\rm sv}}\ln\frac{2(m+1)}\beta.
\]
The algorithm is $\e_{\rm sv}$-differentially private. Each instance uses fresh randomness independent of the input and of other instances. For fixed randomness, $b_j=1$ exactly when $f_j(x)-\tau_j$ is at least a cutoff depending only on $j$, $c$, $\e_{\rm sv}$, and that randomness.
\end{lemma}

This is the AboveThreshold mechanism of \cite[Algorithm~1 and Theorems~3.23--3.24]{DworkRoth14}, applied to the queries $(f_j-\tau_j)/c$ with threshold zero.

\section{Proof of main theorem}\label{sec:main-proof}

In this section we prove our main theorem:

\begin{thm}
For the problem of oblivious-adversary predictions with expert advice, there is an efficient algorithm which achieves (with probability at least $1-1/T$) regret
\[
O\!\left(\sqrt T\log^2 T\log N(\log N+\log\log T)
\sqrt{\log\log T+\log\log N}\right),
\]
and the number of distinct experts which are ever used is at most
\[
O\!\left(\log^6 T\log N(\log N+\log\log T)^2\right)
\]
on every execution.
\label{thm:main}
\end{thm}

Everywhere, let $r=\log T$ and $s=\log N$, and set
$\alpha=1/(2^{10}r(s+\log r))$ and $p=1-1/(2^{8}r)$.

\subsection{Gain-harvesting subroutine}\label{sec:gain-harvest}

We begin by describing a subroutine which, given a baseline algorithm $\Bb$ and a parameter $\ell$, will either gain $\Omt(\ell)$ advantage over $\Bb$ or stop before any expert outperforms $\Bb$ by more than $\Omt(\ell)$. The algorithm will also subscribe to at most $\Ot(1)$ experts.

\begin{prop}\label{prop:main}
Consider the problem of predictions with expert advice over a time horizon of $\twT\le T$. Suppose that we are also given a baseline algorithm $\Bb$ and a parameter $\ell>0$ with $\alpha\ell\ge1$. Then, there is an algorithm $\Aa$ which may \emph{stop} at a time of its choosing, with the following properties:
\begin{enumerate}[label=(\roman*)]
\item\label{item:stopping} For every expert $i$ and every time $t$ up to and including the time at which the algorithm stops, or until it ends if it does not stop,
\begin{equation}\label{eq:stopping}
G_t^i-G_t^\Aa\le2r(\ell+1).
\end{equation}
\item\label{item:gain} Say that the algorithm \emph{fails} if it stops and at that time $t$ we have
\begin{equation}\label{eq:harvest-failure}
G_t^\Aa<G_t^\Bb+\alpha\ell-16\sqrt{\twT}.
\end{equation}
Then, the probability that the algorithm fails is at most $(\log\twT)/32r$.
\item\label{item:gain-always} We always have
\begin{equation}\label{eq:gain-always}
G_t^\Aa\ge G_t^\Bb-16\sqrt{\twT},
\end{equation}
during the course of the whole algorithm.
\item\label{item:subscription} The algorithm subscribes to at most
$\log\twT$ experts other than those used by $\Bb$.
\end{enumerate}
\end{prop}
\begin{proof}

Our algorithm $\Aa$ (described in \cref{alg:harvest-gain}) will be recursive; if $\twT=1$ then we do not stop, take the prediction of $\Bb$, and the conditions are all satisfied since $G^i_1-G^\Bb_1\le1$. Assume then that $\twT>1$. Our algorithm proceeds in two phases.

\begin{algorithm}[!ht]
\caption{\textsc{HarvestGain}: algorithm for \cref{prop:main}}
\label{alg:harvest-gain}
\begin{algorithmic}[1]
\Procedure{HarvestGain}{$\ell,\twT,\Bb$}
  \Require $\alpha\ell\ge1$ and $1\le\twT\le T$.
  \If{$\twT=1$}
    \State Follow $\Bb$ for one round and return without stopping.
  \EndIf
  \State Pick integers $r_i\in\{1,\ldots,1/\alpha\}$ independently with $\Pr[r_i\le j]=p^{1/\alpha-j}$.
  \For{$t=1,\ldots,\twT$}
    \State Make choice using $\Bb$
    \State Observe all gains and update every $G^i_t$
    \If{$t=\twT$} \State Return without stopping. \EndIf
    \If{$G_t^i-G_t^\Bb\ge r_i\alpha\ell$ for some expert $i$}
      \State Choose the first such expert $i^*$; set $r^*\gets r_{i^*}$ and $t^*\gets t$.
      \State Subscribe to $i^*$; set $\twT'\gets\min(\lfloor\twT/2\rfloor,\twT-t^*)$.
      \State Initialize $\Bb'$ by \cref{lem:hedge} on $\Bb$ and $i^*$ for horizon $\twT'$.
      \State Initialize $\Aa'\gets\Call{HarvestGain}{\ell,\twT',\Bb'}$ on the next rounds.
      \State Enter the second phase and break.
    \EndIf
  \EndFor
  \For{$t=t^*+1,\ldots,t^*+\twT'$}
    \State Make choice using $\Aa'$
    \State Observe all gains and update every $G^i_t$
    \State If $\Aa'$ stops, then \textbf{stop}
    \State If $G_t^{i^*}-G_t^\Bb\ge(r^*+1)\alpha\ell$, then \textbf{stop}\label{line:harvest-threshold-stop}
    \State If $t=t^*+\twT'$, then \textbf{stop}
  \EndFor
\EndProcedure
\end{algorithmic}
\end{algorithm}

During the first phase, we always follow the predictions of $\Bb$. At the start of the first phase, we pick, independently for each expert $i$, an integer $r_i\in\{1,\ldots,1/\alpha\}$ according to
\begin{equation}\label{eq:index-cdf}
\Pr[r_i\le j]=p^{1/\alpha-j},
\qquad 1\le j\le1/\alpha.
\end{equation}
The first time before the horizon that $G^i_t-G^\Bb_t\ge r_i\alpha\ell$ for any index $i$, we enter the second phase, breaking ties by choosing the first expert. In this case, we say that the algorithm \emph{transitions with expert $i$ and index $r_i$ at time $t$}. If the algorithm never transitions, then it does not stop. Since $r_i\ge1$, every run consumes at least one round before a transition.

When we enter the second phase with expert $i^*$ at index $r^*=r_{i^*}$ at time $t^*$, subscribe to expert $i^*$, and set
$\twT'=\min(\lfloor\twT/2\rfloor,\twT-t^*)$. Let $\Bb'$ be the
two-expert Hedge algorithm from \cref{lem:hedge} run on $\Bb$ and $i^*$
for horizon $\twT'$, started at time $t^*$. By \cref{lem:hedge},
for every $t$ in the second phase we have
\begin{equation}\label{eq:gain-bb}
 G^{\Bb'}_{(t^*,t]}\ge G^\Bb_{(t^*,t]}-2\sqrt{\twT'},
\end{equation}
and
\begin{equation}\label{eq:gain-i-star}
 G^{\Bb'}_{(t^*,t]}\ge G^{i^*}_{(t^*,t]}-2\sqrt{\twT'}.
\end{equation}

Then, we run a recursive copy of the algorithm (call it $\Aa'$) starting at time $t^*$, with time horizon $\twT'$, and with $\Bb'$ in place of $\Bb$. We stop if $\Aa'$ stops. Additionally, if at any point we have $G^{i^*}_t-G^\Bb_t\ge(r^*+1)\alpha\ell$, then we stop the algorithm early. After $\twT'$ steps have elapsed, we also stop the algorithm if it has not stopped already. Notably, if the algorithm enters the second phase, then it will always stop.

We now show that the algorithm satisfies the listed properties.

\paragraph{Property \ref{item:gain-always}}
During the first phase, this is satisfied trivially. Assume then that we are in the second phase, and that the algorithm entered the second phase with expert $i^*$ at time $t^*$. Then, at any time $t$ in the second phase, we have
\begin{align*}
 G_t^\Aa
 &=G_{t^*}^\Bb+G_{(t^*,t]}^{\Aa'}\\
 &\ge G_{t^*}^\Bb+G_{(t^*,t]}^{\Bb'}-16\sqrt{\twT'}
       \qquad\text{(by induction)}\\
 &\ge G_{t^*}^\Bb+G^\Bb_{(t^*,t]}-2\sqrt{\twT'}-16\sqrt{\twT'}
       \qquad\text{(by \eqref{eq:gain-bb})}\\
 &\ge G_t^\Bb-16\sqrt{\twT},
\end{align*}
as desired, where the last step uses $\twT'\le\twT/2$.

\paragraph{Property \ref{item:stopping}}
For \eqref{eq:stopping}, we prove the stronger bound
\[
 G^i_t-G^\Aa_t\le (1+\log\twT)(\ell+1).
\]
It holds for $\twT=1$. Until a transition, every expert's advantage over $\Bb$ is at most $\ell+1$: its threshold is at most $\ell$, and an advantage increases by at most one in a round. This also holds on the final round if the run ends without transitioning. After a transition, induction gives
\begin{align*}
 G_t^i-G_t^\Aa
 &=(G_{t^*}^i-G_{t^*}^\Bb)
   +(G_{(t^*,t]}^i-G_{(t^*,t]}^{\Aa'})\\
 &\le(\ell+1)+(1+\log\twT')(\ell+1)\\
 &\le(1+\log\twT)(\ell+1).
\end{align*}
Here $\twT'\le\twT/2$ gives the last inequality.
Since $1+\log\twT\le2r$, the claimed bound follows.

\paragraph{Property \ref{item:subscription}}
$\Aa$ only subscribes to the experts that $\Aa'$ subscribes to, plus
the expert $i^*$ that triggered the transition to the second phase.
Thus this property holds by induction, since
$\log\twT'\le\log\twT-1$.

\paragraph{Property \ref{item:gain}}
Fix the gain sequence and the entire random tape of $\Bb$. For a fixed expert $i$ and index $j\ge1$, let $t_j$ be the first time $t\le\twT$ such that $G^i_t-G^\Bb_t\ge j\alpha\ell$ (and say $t_j=\infty$ if there is no such time). We say that an index $1\le j\le1/\alpha$ is \emph{bad} (for a given $i$) if $t_j<\infty$ and
\[
 t_{j+1}>t_j+\twT/2,
\]
and \emph{good} otherwise. Note that an expert $i$ can have at most two bad indices. First we show the following lemma.

\begin{lemma}
We have, for each expert $i$,
\begin{equation}\label{eq:stopping-uniform}
 \Pr[\x{$\Aa$ transitions with bad index of $i$}]
 \le p^{1/\alpha-1}
   +2(1-p)\cdot\Pr[\x{$\Aa$ transitions with $i$}].
\end{equation}
\end{lemma}
\begin{proof}
Fix $i$. For each index $1\le j\le1/\alpha$, let $v_j$ be the probability that $\Aa$ transitions with expert $i$ conditioned on $r_i=j$. Note that $v_j$ decreases as $j$ increases, by coupling everything except the choice of $r_i$. For every $2\le j\le1/\alpha$, \eqref{eq:index-cdf} gives
\[
\Pr[r_i=j]=(1-p)\Pr[r_i\le j].
\]
It follows that
\[
\Pr[r_i=j]v_j\le(1-p)\sum_{j'\le j}\Pr[r_i=j']v_{j'}
\le(1-p)\Pr[\x{$\Aa$ transitions with $i$}].
\]
For $j=1$, we instead use $\Pr[r_i=1]v_1\le p^{1/\alpha-1}$. Adding up these bounds over the at most two bad indices gives \eqref{eq:stopping-uniform}.
\end{proof}

Adding up \eqref{eq:stopping-uniform} over all experts, we get that
\begin{equation}\label{eq:stopping-bad}
 \Pr[\x{$\Aa$ transitions with any bad index}]
 \le Np^{1/\alpha-1}+2(1-p)\cdot\Pr[\x{$\Aa$ transitions}]
 \le Np^{1/\alpha-1}+2(1-p).
\end{equation}

\begin{lemma}
If $\Aa$ fails, then it must have either transitioned with a bad index, or $\Aa'$ must have failed.
\end{lemma}
\begin{proof}
Suppose otherwise, and that $\Aa$ stopped with a good index, and the
recursive run did not fail.
The first transition occurs at $t^*=t_{r^*}$, so goodness gives
\[
 t_{r^*+1}\le\min(\twT,t^*+\lfloor\twT/2\rfloor)
 =t^*+\twT'.
\]
Thus, expert $i^*$ reaches its next threshold by time $t^*+\twT'$, causing $\Aa$ to stop due to the threshold condition (i.e., at line~\ref{line:harvest-threshold-stop} of \cref{alg:harvest-gain}) if it has not stopped already. The algorithm may also stop earlier because $\Aa'$ stops. We split into two cases according to which of these conditions causes $\Aa$ to stop.

If $\Aa$ stops due to the threshold condition, then at the stopping time $t$ we have $G^{i^*}_t-G^\Bb_t\ge(r^*+1)\alpha\ell$. At the transition time $t^*$, we had $G^{i^*}_{t^*}-G^\Bb_{t^*}<r^*\alpha\ell+1$. Therefore, we have
\[
 G^{i^*}_{(t^*,t]}-G^\Bb_{(t^*,t]}\ge\alpha\ell-1.
\]
We can then bound:
\begin{align*}
 G_t^\Aa-G_t^\Bb
 &=G_{(t^*,t]}^{\Aa'}-G_{(t^*,t]}^\Bb\\
 &\ge G_{(t^*,t]}^{\Bb'}-16\sqrt{\twT'}-G_{(t^*,t]}^\Bb
       \qquad\x{(by property \ref{item:gain-always} of $\Aa'$)}\\
 &\ge G_{(t^*,t]}^{i^*}-2\sqrt{\twT'}-16\sqrt{\twT'}-G_{(t^*,t]}^\Bb\\
 &\ge\alpha\ell-1-18\sqrt{\twT'}\\
 &\ge\alpha\ell-16\sqrt{\twT}.
\end{align*}
So $\Aa$ does not fail, a contradiction.

On the other hand, if $\Aa$ stops because $\Aa'$ stopped, then since $\Aa'$ did not fail, we may bound
\begin{align*}
 G_t^\Aa-G_t^\Bb
 &=G_{(t^*,t]}^{\Aa'}-G_{(t^*,t]}^\Bb\\
 &\ge G_{(t^*,t]}^{\Bb'}+\alpha\ell-16\sqrt{\twT'}
       -G_{(t^*,t]}^\Bb
       \qquad\x{(since $\Aa'$ did not fail)}\\
 &\ge\alpha\ell-16\sqrt{\twT'}-2\sqrt{\twT'}
       \qquad\x{(by \eqref{eq:gain-bb})}\\
 &\ge\alpha\ell-16\sqrt{\twT},
\end{align*}
again contradicting the assumption that $\Aa$ fails.
\end{proof}

By \eqref{eq:stopping-bad} and the definitions of $\alpha$ and $p$, the probability of a bad transition is at most
\[
\begin{aligned}
 Np^{1/\alpha-1}+2(1-p)
 &\le\exp\!\left(\ln N-4(s+\log r)+\frac1{2^8r}\right)+\frac1{2^7r}\\
 &\le\frac1{32r}.
\end{aligned}
\]
By induction, property~\ref{item:gain} of $\Aa'$ bounds its failure probability by $(\log\twT')/32r\le(\log\twT-1)/32r$. The preceding lemma says that $\Aa$ can fail only if it transitions with a bad index or $\Aa'$ fails. A union bound over these two events gives a failure probability of at most
\[
 \frac1{32r}+\frac{\log\twT-1}{32r}
 =\frac{\log\twT}{32r}.
\]
This completes the proof of property \ref{item:gain}.
\end{proof}

\subsection{Main algorithm}

Now we show how to use \cref{prop:main} to get an algorithm. The full algorithm is given in \cref{alg:main}.

Let
\[
L_0=2^{25}\sqrt Tr^2s(s+\log r)\sqrt{\log(r+s)}.
\]
Let $a^i_t$ be the shifted advantage\footnote{Here, the shifted advantage is defined as the advantage plus $L_0$: the shifted advantage against expert $i$ is $G^{\text{alg}}-G^i+L_0$.} that the algorithm has over expert $i$. We start with $L=L_0$, a lower bound on all the shifted advantages. We will work to increase all the shifted advantages to at least $2L$, then double $L$ and repeat. We will show that (with high probability) we can ensure that the shifted advantage of the algorithm never goes below 0, implying that the regret of the algorithm is at most $L_0$. We assume $L_0<T$, since otherwise the regret bound trivially holds.

Say we are at the beginning of one such stage (at time $t_0$), with some $L\ge L_0$.

Define the multiplicative weights distribution $\Dd$ at time $t_0$ with parameter $\eta = 8s/L$:
\begin{equation}
\Dd(i) \propto \exp(-\eta a^i_{t_0}).
\end{equation}
Also, define the softmin of the shifted advantages, which will serve as our potential function:
\begin{equation}
S_t = -\f{1}{\eta} \ln\!\p{ \sum_i \exp(-\eta a^i_t)}.
\end{equation}
We assume that this value initially satisfies
\begin{equation} \label{eq:softmin-invariant}
S_{t_0}\ge7L/8.
\end{equation}
At the beginning of the algorithm, this follows from the definition of the shifted advantages, and below we show that it is restored whenever $L$ is doubled.

Set $\ell=L/(64rs)$, so that $\eta=1/(8r\ell)$, and let
\[
 q=\frac{\alpha}{2^{10}r},\qquad
 m=\frac{4r}q.
\]
\begin{algorithm}[!ht]
\caption{Main algorithm, including boosting routine}\label{alg:main}
\begin{algorithmic}[1]
\Procedure{BoostAdvantage}{$t_0,L$}
  \Require $t_0$ is current time; $L\ge L_0$
  \State $\eta\gets8s/L$; $\ell\gets L/(64rs)$.
  \State Set $\Dd(i)\propto\exp(-\eta a^i_{t_0})$.
  \State Sample a multiset $I=(i_1,\dots,i_m)$ of $m$ experts independently from $\Dd$.
  \State Subscribe to every expert in $I$.
  \State Initialize $\Bb$ as multiplicative weights with rate $\sqrt{\ln m/T}$ on the experts in $I$.
  \State $\twTrem\gets T-t_0$.
  \State Run $\Call{HarvestGain}{\ell,\twTrem,\Bb}$ until it stops (or the remaining time elapses).
\EndProcedure
\Procedure{Main}{}
  \State $L_0\gets2^{25}\sqrt Tr^2s(s+\log r)\sqrt{\log(r+s)}$.
  \If{$L_0\ge T$}
    \State Subscribe to one expert, follow it for $T$ rounds, and return.
  \EndIf
  \State Define shifted advantages $a_t^i=L_0+G_t^{\rm alg}-G_t^i$ for all experts $i$.
  \State $L\gets L_0$.
  \For{$2r$ iterations}
    \For{$2^9rs/\alpha$ iterations}
      \State $t_0\gets$ current time; return if $t_0=T$.
      \State $\Call{BoostAdvantage}{t_0,L}$.
    \EndFor
    \State $L\gets2L$.
  \EndFor
  \State Follow an already subscribed expert for all remaining rounds.
\EndProcedure
\end{algorithmic}
\end{algorithm}

Now, pick $m$ samples $I=\{i_1,\dots,i_m\}$ from $\Dd$, and subscribe to those experts.
For a fixed time $t$, choose $u_t$ such that $\Pr_{i\sim\Dd}[G^i_{(t_0,t]}>u_t]\le q$ and
$\Pr_{i\sim\Dd}[G^i_{(t_0,t]}\ge u_t]\ge q$. Then
\[
 \Pr\left[\max_{j\in I}G^j_{(t_0,t]}<u_t\right]
 \le(1-q)^m\le e^{-mq}\le\frac1{4T^3},
\]
where the probability is over the random choice of $I$.
By a union bound over all times and over all samplings,
with probability at least $1-1/4T$, the best expert in $I$ is always
beaten by at most $q$ mass of experts (where mass is measured under
$\Dd$). We assume henceforth that this is the case.

Let $\Bb$ be the multiplicative weights algorithm of \cref{lem:hedge} on the experts in $I$ with parameter $\sqrt{\ln m/T}$; note that we have
\begin{equation}\label{eq:gain-bb-2}
 G^\Bb_{(t_0,t]}\ge G^i_{(t_0,t]}-2\sqrt{T\ln m},
\end{equation}
for all $i\in I$ and all $t$, by the property of multiplicative weights. Indeed, by the earlier argument, at every time $t$ this holds for all but a $q$ fraction of the experts, where the experts are weighted by $\Dd$. Let $J_t$ be the set of experts for which \eqref{eq:gain-bb-2} does not hold at time $t$; we then have
\[
 \Dd(J_t)\le q
\]
simultaneously for every $t$.
Now, run the algorithm $\Aa$ of \cref{prop:main} using $\Bb$, with time horizon $\twT$ equal to the remaining time, and with $\ell=L/(64rs)$. The choice of $L_0$ gives $\alpha\ell\ge1$, as required. We will bound the change in $S$ after $\Aa$ stops (say at time $t$). We have
\begin{align*}
S_t - S_{t_0}
&= -\f{1}{\eta} \ln\!\p{ \sum_i \exp(-\eta a^i_t)} + \f{1}{\eta} \ln\!\p{ \sum_i \exp(-\eta a^i_{t_0})} \\
&= -\f{1}{\eta} \ln\!\paf{ \sum_i \exp(-\eta a^i_t) }{ \sum_i \exp(-\eta a^i_{t_0})} \\
&= -\f{1}{\eta} \ln\!\paf{ \sum_i \exp(-\eta (a^i_t - a^i_{t_0})) \cdot \exp(-\eta a^i_{t_0}) }{ \sum_i \exp(-\eta a^i_{t_0})} \\
&= -\f{1}{\eta} \ln \E_{i \sim \Dd} \exp(-\eta (a^i_t - a^i_{t_0})) \\
&= -\f{1}{\eta} \ln \E_{i \sim \Dd} \exp(-\eta (G^\Aa_{(t_0, t]} - G^i_{(t_0, t]})),
\end{align*}
Property~\ref{item:stopping} of $\Aa$ gives
\[
 \eta(G^i_{(t_0,t]}-G^\Aa_{(t_0,t]})
 \le2\eta r(\ell+1)\le1.
\]
For $i\notin J_t$, we use \eqref{eq:gain-bb-2}; for $i\in J_t$, the preceding inequality bounds the exponential term by $e$. Splitting the sum into these two sets gives
\begin{equation}
 \label{eq:potential-split}
 \begin{split}
 e^{-\eta(S_t-S_{t_0})}
 &=\sum_i\Dd(i)e^{\eta(G^i_{(t_0,t]}-G^\Aa_{(t_0,t]})}\\
 &\le \sum_{i\notin J_t}\Dd(i)\exp\!\left(\eta\left(2\sqrt{T\ln m}+G^\Bb_{(t_0,t]}-G^\Aa_{(t_0,t]}\right)\right)\\
 &\qquad+e\sum_{i\in J_t}\Dd(i)\\
 &\le \exp\!\left(\eta\left(2\sqrt{T\ln m}+G^\Bb_{(t_0,t]}-G^\Aa_{(t_0,t]}\right)\right)+eq.
 \end{split}
\end{equation}
The last inequality uses $\sum_{i\notin J_t}\Dd(i)\le1$ and $\Dd(J_t)\le q$.
Now, we analyze what happens if $\Aa$ fails and what happens if it does not fail. The choice of $L_0$ gives
\[
 2\sqrt{T\ln m}+16\sqrt T\le\frac{\alpha\ell}{16}.
\]
We also have $q=\eta\alpha\ell/2^7$ and $0<\eta\alpha\ell=\alpha/8r\le1$.
If $\Aa$ does not fail, property~\ref{item:gain} gives
\[
 G^\Aa_{(t_0,t]}-G^\Bb_{(t_0,t]}\ge\alpha\ell-16\sqrt T,
\]
and hence
\[
 2\sqrt{T\ln m}+G^\Bb_{(t_0,t]}-G^\Aa_{(t_0,t]}
 \le2\sqrt{T\ln m}+16\sqrt T-\alpha\ell
 \le-15\alpha\ell/16.
\]
Substituting this and $q=\eta\alpha\ell/2^7$ into \eqref{eq:potential-split} gives
\[
 e^{-\eta(S_t-S_{t_0})}\le e^{-15\eta\alpha\ell/16}+e\eta\alpha\ell/2^{7}
 \le e^{-\eta\alpha\ell/2},
\]
where we used $e^{-15x/16}+ex/2^7\le e^{-x/2}$ for $0<x\le1$, with $x=\eta\alpha\ell$.
Consequently,
\begin{equation}
 \label{eq:potential-increase}
 S_t-S_{t_0}\ge\frac{\alpha\ell}{2}.
\end{equation}
On the other hand, if $\Aa$ fails, we still have the bound from property \ref{item:gain-always} of $\Aa$, which tells us that $G^\Aa_{(t_0,t]}-G^\Bb_{(t_0,t]}\ge-16\sqrt T$. Substituting this and the bound on $2\sqrt{T\ln m}+16\sqrt T$ into \eqref{eq:potential-split} gives
\[
 e^{-\eta(S_t-S_{t_0})}\le e^{\eta\alpha\ell/16}+e\eta\alpha\ell/2^{7}\le e^{\eta\alpha\ell/8},
\]
where we used $e^{x/16}+ex/2^7\le e^{x/8}$ for $x>0$, with $x=\eta\alpha\ell$. Hence
\begin{equation}\label{eq:potential-small-decrease}
 S_t-S_{t_0}\ge-\frac{\alpha\ell}{8}.
\end{equation}
The same bound holds at every time during the run.

For the current run of $\Aa$, let $\qfail$ denote its failure probability (conditioned on everything that has happened prior to this run). By property \ref{item:gain}, we have $\qfail\le1/32\le1/8$. With (conditional) probability at least $1-\qfail$, $\Aa$ does not fail and therefore (if $\Aa$ does stop) $S_t-S_{t_0}$ increases by at least $\alpha\ell/2$, and with the remaining conditional probability, $S_t-S_{t_0}$ decreases by at most $\alpha\ell/8$. Thus, applying Azuma--Hoeffding (\cref{lem:azuma-hoeffding}) to the failure indicators\footnote{Here, if $\Aa$ never stops, we pretend that $S_t-S_{t_0}$ did indeed increase by $\alpha\ell/2$, for the purposes of applying Azuma--Hoeffding.}, as we repeat this process (each time updating $\Dd$ and resampling $I$), the value of $S_t$ will (with high probability) never go below $L/2$ at the ends of these runs and eventually, after $2^9rs/\alpha$ stopped runs with the same value of $L$, go above $2L$. The concentration event has probability at least $1-1/4T$ simultaneously for all values of $L$ used by the algorithm.

If an instantiation of \cref{prop:main} ever fails to stop, then \eqref{eq:potential-small-decrease} gives
\[
 S_t-S_{t_0}\ge-\frac{\alpha\ell}{8}>-L/4.
\]
Thus the final shifted advantage against every expert is positive, which already gives regret at most $L_0$.

Once $S_t\ge2L$, the inequality $S_t\le\min_ia^i_t$ gives $\min_ia^i_t\ge2L$. We now double $L$, thus halving $\eta$. With the new value of $\eta$,
\[
 S_t\ge\min_ia^i_t-\frac{\ln N}{\eta}
 \ge2L-\frac L4=\frac{7(2L)}8,
\]
restoring \eqref{eq:softmin-invariant}. We can therefore repeat the process. Eventually (after at most $2r$ iterations) we will get to $L>4T>2(T+L_0)$, which is impossible (since it implies $S_t>T+L_0$), so the fallback is never used on this event. Taking a union bound over the failure probabilities discussed gives a total failure probability at most $1/2T$.

It remains to count the number of experts to which we subscribe. Each run of \textsc{BoostAdvantage} subscribes to at most $m$ sampled experts, and the corresponding run of \textsc{HarvestGain} subscribes to at most $\log T$ additional experts. Between each doubling of $L$, there are at most $2^9rs/\alpha$ runs of \textsc{BoostAdvantage}, and there are at most $2r$ such doublings. Thus the total number of distinct experts which are ever used is at most
\[
 \frac{2^{10}r^2s}{\alpha}(m+2r)\le2^{43}r^6s(s+\log r)^2,
\]
where the displayed bound follows by substituting the values of $\alpha$ and $m$.
By the discussion of mixed predictions in \cref{sec:problem-setup}, this proves \cref{thm:main}.

\section{Differentially private version} \label{sec:dp}

In this section we prove the differentially private version of \cref{thm:main}.

\begin{thm}
For the problem of oblivious-adversary predictions with expert advice, for any $0<\e\le1$, there is an $\e$-differentially private algorithm which achieves expected regret
\[
O\!\left(\begin{aligned}
 &\sqrt T\log^2 T\log N(\log N+\log\log T)
  \sqrt{\log\log T+\log\log N}\\
 &\quad+\frac{\log^9 T\log^2 N(\log N+\log\log T)^3
  (\log\log T+\log\log N)}{\e}
\end{aligned}\right).
\]
The algorithm runs in polynomial time.
\label{thm:main-dp}
\end{thm}

We use the parameters $r,s,\alpha,p,q,m$ from the nonprivate construction
and assume $0<\e\le1$.

We will imagine the algorithm as having two sources of randomness,
$\Rr$ and $\Ss$. $\Ss$ will be used only to simulate the internal
randomness of instantiations of \cref{lem:hedge-dp}, with different
instantiations using independent parts of $\Ss$.
We will restrict ourselves \emph{never} to use the randomness $\Ss$
(and therefore also the outputs of these instantiations) for anything
other than deciding which prediction to make at each time step while
the algorithm is running (or as inputs to other instantiations of
\cref{lem:hedge-dp}). In particular, we will never use $\Ss$ to make
any decisions about when to subscribe to new experts, when to switch
to a different instantiation of \cref{lem:hedge-dp}, when to transition
to a different phase of our algorithm, and so on. This will be necessary
so that we can use the expected regret results of \cref{lem:hedge-dp}
at arbitrary randomized stopping times (without using a union bound
over timesteps), which will never depend on $\Ss$.
We write $\ES[\cdot]$ for expectation over the randomness of $\Ss$;
that is, $\ES[\cdot]=\E[\cdot\mid\Rr]$.

\subsection{Gain-harvesting subroutine} \label{sec:gain-harvest-dp}

We begin by describing a differentially private version of the
gain-harvesting subroutine of \cref{sec:gain-harvest}: an algorithm
which, roughly, given a baseline algorithm $\Bb$, will capture the gain
of any expert that outperforms $\Bb$ by too much.

All inputs except the behavior of $\Bb$
are independent of $\Ss$. We use privacy parameters $\e_{\mathrm A}$
and $\esv$ for the scalar trees in recursive two-expert Hedge
instances and for the sparse-vector mechanisms, respectively. Their
values will be chosen later in \cref{sec:main-dp}. We additionally define
\[
\asv=\frac{2^8(r+s)}{\esv}.
\]

\begin{prop}\label{prop:main-dp}
Consider the problem of predictions with expert advice over a time
horizon of $\twT\le T$. Suppose that we are given a parameter $\ell$
with $\alpha\ell\ge\max(8,16\asv)$. Suppose also that we are given a baseline gain
function $G_t^*$ which is increasing and 1-Lipschitz with $G_0^*=0$,
and an algorithm $\Bb$ (whose behavior may depend on $\Ss$) such that,
for all $t$ independent of $\Ss$, we have $\ES[G_t^\Bb]\ge G_t^*-c$,
for some parameter $c\ge0$ unknown to the algorithm.
Then, \cref{alg:harvest-gain-dp} gives an algorithm $\Aa$ which may \emph{stop} at a time of its choosing and satisfies the following properties:
\begin{enumerate}[label=(\roman*)]
\item\label{item:stopping-dp} With probability at least $1-T^{-3}$, simultaneously for every expert $i$ and every time $t$ up to and including the stopping time, or until the algorithm ends if it does not stop,
\begin{equation}\label{eq:dp-harvest-cap}
G_t^i-G_t^*\le2\ell\log\twT+1.
\end{equation}
\item\label{item:gain-dp} Say that the algorithm \emph{fails} if it stops and at the stopping time $t$ we have
\begin{equation}\label{eq:dp-harvest-gain}
\ES[G_t^\Aa]<G_t^*-c+\alpha\ell/2-8\sqrt\twT-\frac{32r^2\ln(64r)\log\twT}{\e_{\mathrm A}}.
\end{equation}
Then, the probability that the algorithm fails is at most $(\log\twT)/16r$.
\item\label{item:gain-always-dp} We always have
\begin{equation}\label{eq:dp-harvest-baseline}
\ES[G_t^\Aa]\ge\ES[G_t^\Bb]-8\sqrt\twT-\frac{32r^2\ln(64r)\log\twT}{\e_{\mathrm A}},
\end{equation}
during the course of the whole algorithm (for any $t$ independent of $\Ss$).
\item\label{item:subscription-dp} The algorithm subscribes to at most
$\log\twT$ experts other than those used by $\Bb$.
\end{enumerate}
\end{prop}

\begin{proof}
Our algorithm $\Aa$ (described in \cref{alg:harvest-gain-dp}) will be recursive; if $\twT=1$ then we do not stop, take the prediction of $\Bb$, and the conditions are all satisfied since $G^i_1-G^*_1\le1$. Assume then that $\twT>1$. Our algorithm proceeds in two phases.

\begin{algorithm}[!ht]
\caption{\textsc{HarvestGainDP}: algorithm for \cref{prop:main-dp}}
\label{alg:harvest-gain-dp}
\begin{algorithmic}[1]
\Procedure{HarvestGainDP}{$\ell,\twT,G^*,\Bb$}
  \Require $\alpha\ell\ge\max(8,16\asv)$ and $\twT\le T$.
  \If{$\twT=1$}
    \State Follow $\Bb$ for one round and \textbf{return} without stopping.
  \EndIf
  \State Pick integers $r_i\in\{1,\ldots,1/\alpha\}$ independently with $\Pr[r_i\le j]=p^{1/\alpha-j}$.
  \State Initialize \svtr{} by \cref{lem:sparse-vector} with sensitivity $4$ and privacy parameter $\esv$.
  \For{$t=1,\ldots,\twT$}
    \State Make choice using $\Bb$
    \State Observe all gains and update every $G^i_t$
    \If{$t=\twT$} \State Return without stopping. \EndIf
    \State Query \svtr{} with $G^i_t-G^*_t-r_i\alpha\ell\ge\alpha\ell/8$ for $i=1,\ldots,N$ in order, until it returns true.
    \If{\svtr{} returns true for an expert $i^*$}
      \State Set $r^*\gets r_{i^*}$ and $t^*\gets t$.
      \State Subscribe to $i^*$; set $\twT'\gets\min(\lfloor\twT/2\rfloor,\twT-t^*)$.
      \State Set $H^*_s\gets G^*_{(t^*,t^*+s]}$.
      \State Initialize $\Bb'$ by \cref{lem:hedge-dp} on $\Bb$ and $i^*$ for horizon $\twT'$ with parameter $\e_{\mathrm A}$.
      \State If $\twT'=1$, take $\Bb'=\Bb$.
      \State Initialize $\Aa'\gets\Call{HarvestGainDP}{\ell,\twT',H^*,\Bb'}$ on the next rounds.
      \State Initialize \svstop{} with sensitivity $4$ and privacy parameter $\esv$.
      \State Enter the second phase and break.
    \EndIf
  \EndFor
  \For{$t=t^*+1,\ldots,t^*+\twT'$}
    \State Make choice using $\Aa'$
    \State Observe all gains and update every $G^i_t$
    \State If $\Aa'$ stops, then \textbf{stop}
    \State Query \svstop{} with $G^{i^*}_t-G^*_t-r^*\alpha\ell\ge7\alpha\ell/8$.
    \State If \svstop{} returns true, then \textbf{stop}
    \State If $t=t^*+\twT'$, then \textbf{stop}
  \EndFor
\EndProcedure
\end{algorithmic}
\end{algorithm}

During the first phase, we always follow the predictions of $\Bb$.
At the start of the first phase, we pick, independently for each expert
$i$, an integer $r_i$ according to
\[
 \Pr(r_i=1)=p^{1/\alpha-1},\qquad
 \Pr(r_i=j)=(1-p)p^{1/\alpha-j}\quad(2\le j\le 1/\alpha).
\]
We then run the transition mechanism \svtr{} (\cref{lem:sparse-vector})
with privacy parameter $\esv$, after each round $t<\twT$ querying,
for every expert (in order), if
\begin{equation} \label{eq:dp-transition-test}
 G^i_t-G^*_t-r_i\alpha\ell\ge\alpha\ell/8.
\end{equation}
If \svtr{} returns true for some expert $i$ at time $t$, then we enter
the second phase. In this case, we say that the algorithm
\emph{transitions with expert $i$ and index $r_i$ at time $t$}.
If the algorithm never transitions, then it does not stop.

When we enter the second phase with expert $i^*$ at index $r^*=r_{i^*}$ at time $t^*$,
subscribe to expert $i^*$, and set
\[
 \twT'=\min(\lfloor\twT/2\rfloor,\twT-t^*),\qquad
 H^*_s=G^*_{(t^*,t^*+s]}.
\]
Let $\Bb'$ be the two-expert private Hedge algorithm from \cref{lem:hedge-dp}, run on
$\Bb$ and $i^*$, started at time $t^*$ and run with scalar-tree privacy
parameter $\e_{\mathrm A}$ for at most $\twT'$ time steps. If $\twT'=1$, simply take $\Bb'=\Bb$. (Note that
$\Bb'$ depends on $\Ss$, both with its own randomness and indirectly
through $\Bb$, so we may not use its output to make any decisions.)
Let
\[
 c'=c-G_{t^*}^*+\ES[G_{t^*}^\Bb]+2\sqrt{\twT'}+\frac{32r^2\ln(64r)}{\e_{\mathrm A}}.
\]
The assumption on $\Bb$ gives $c'\ge0$. By \cref{lem:hedge-dp},
for every $t$ in the second phase we have
\begin{equation}\label{eq:gain-bb-dp}
 \ES[G_{(t^*,t]}^{\Bb'}]
 \ge\ES[G_{(t^*,t]}^\Bb]-2\sqrt{\twT'}-\frac{32r^2\ln(64r)}{\e_{\mathrm A}},
\end{equation}
and
\begin{equation}\label{eq:gain-i-star-dp}
 \ES[G_{(t^*,t]}^{\Bb'}]
 \ge G_{(t^*,t]}^{i^*}-2\sqrt{\twT'}-\frac{32r^2\ln(64r)}{\e_{\mathrm A}}.
\end{equation}

\begin{lemma}\label{lem:gain-bb-prior-dp}
For every $t$ in the second phase, we have
$\ES[G_{(t^*,t]}^{\Bb'}]\ge H^*_{t-t^*}-c'$.
\end{lemma}
\begin{proof}
From \eqref{eq:gain-bb-dp}, we have
\begin{align*}
 \ES[G_{(t^*,t]}^{\Bb'}]
 &\ge\ES[G_{(t^*,t]}^\Bb]-2\sqrt{\twT'}-\frac{32r^2\ln(64r)}{\e_{\mathrm A}}\\
 &=\ES[G_t^\Bb]-\ES[G_{t^*}^\Bb]-2\sqrt{\twT'}-\frac{32r^2\ln(64r)}{\e_{\mathrm A}}\\
 &\ge G_t^*-c-\ES[G_{t^*}^\Bb]-2\sqrt{\twT'}-\frac{32r^2\ln(64r)}{\e_{\mathrm A}}\\
 &=G_{(t^*,t]}^*+G_{t^*}^*-c-\ES[G_{t^*}^\Bb]-2\sqrt{\twT'}-\frac{32r^2\ln(64r)}{\e_{\mathrm A}}\\
 &=H^*_{t-t^*}-c',
\end{align*}
as desired.
\end{proof}
Then, we run a recursive copy of the algorithm (call it $\Aa'$)
starting at time $t^*$, with time horizon $\twT'$, and with $H^*,\Bb'$
in place of $G^*,\Bb$; by \cref{lem:gain-bb-prior-dp}, $\Bb'$ satisfies the required condition. We stop if $\Aa'$ stops. Additionally, we run
the stopping mechanism \svstop{} (with privacy parameter $\esv$)
querying, at every time step, if
\begin{equation} \label{eq:dp-stopping-test}
 G^{i^*}_t-G^*_t-r^*\alpha\ell\ge7\alpha\ell/8.
\end{equation}
If so, we stop the algorithm early. After $\twT'$ steps have elapsed,
we also stop the algorithm if it has not stopped already. Notably,
if the algorithm enters the second phase, then it will always stop.
Both sparse-vector mechanisms use sensitivity $4$; the privacy parameters
are specified below.

Each sparse-vector instance makes at most $NT$ queries. Since
$32\ln(8r(NT+1)T^3)\le2^8(r+s)$, \cref{lem:sparse-vector} and the choice of $\asv$ imply that its answers are accurate to within $\asv\le\alpha\ell/16$ except with probability at most $1/(4rT^3)$. There are at most $4r$ instances, so all answers are accurate with probability at least $1-T^{-3}$.

We now show that the algorithm satisfies the listed properties.

\paragraph{Property \ref{item:gain-always-dp}}
During the first phase, this is satisfied trivially. During the second
phase, we have
\begin{align*}
 \ES[G_t^\Aa]
 &=\ES[G_{t^*}^\Bb]+\ES[G_{(t^*,t]}^{\Aa'}]\\
 &\ge\ES[G_{t^*}^\Bb]+\ES[G_{(t^*,t]}^{\Bb'}]-8\sqrt{\twT'}-\frac{32r^2\ln(64r)\log\twT'}{\e_{\mathrm A}}
     \qquad\text{(by induction)}\\
 &\ge\ES[G_t^\Bb]-10\sqrt{\twT'}-\frac{32r^2\ln(64r)(1+\log\twT')}{\e_{\mathrm A}}
     \qquad\text{(by \eqref{eq:gain-bb-dp})}\\
 &\ge\ES[G_t^\Bb]-8\sqrt\twT-\frac{32r^2\ln(64r)\log\twT}{\e_{\mathrm A}},
\end{align*}
as desired.

\paragraph{Property \ref{item:stopping-dp}}
Assume that all sparse-vector answers are accurate to within $\asv$. Every output of $0$ from \svtr{} implies
$G_t^i-G_t^*\le r_i\alpha\ell+3\alpha\ell/16\le\ell+3\alpha\ell/16$.
At the transition round, experts not yet queried obey this bound from
the previous round, with an additional one for the single-round change.
The same argument handles the unqueried final round if no transition
occurs; at the first round use $G_0^i-G_0^*=0$. Therefore, throughout
the first phase,
\[
 G_t^i-G_t^*\le\ell+3\alpha\ell/16+1\le2\ell.
\]
Thus property~\ref{item:stopping-dp} holds trivially if the algorithm does not enter the second phase.
Assume then that it does enter the second phase, at time $t^*$.
Consider an arbitrary expert $i$ and time $t>t^*$ prior to or at stopping. Then we have
\begin{align*}
 G_t^i-G_t^*
 &=(G_{(t^*,t]}^i-H^*_{t-t^*})+(G_{t^*}^i-G_{t^*}^*)\\
 &\le G_{(t^*,t]}^i-H^*_{t-t^*}+2\ell\\
 &\le(2\ell\log\twT'+1)+2\ell\qquad\x{(by induction)}\\
 &\le2\ell\log\twT+1,
\end{align*}
as desired, since $\twT'\le\twT/2$.

\paragraph{Property \ref{item:subscription-dp}}
$\Aa$ only subscribes to the experts that $\Aa'$ subscribes to, plus
the expert $i^*$ that triggered the transition to the second phase.
Thus this property holds by induction, since
$\log\twT'\le\log\twT-1$.

\paragraph{Property \ref{item:gain-dp}}
For a fixed expert $i$ and index $j\ge1$, let $t_j$ be the first time $t\le\twT$
such that $G_t^i-G_t^*\ge j\alpha\ell$ (and say that
$t_j=\infty$ if there is no such time).
We say that an index $1\le j\le1/\alpha$ is \emph{bad}
(for a given $i$) if $t_j<\infty$ and
$t_{j+1}>t_j+\twT/2$, and \emph{good} otherwise.
Note that an expert $i$ can have at most two bad indices. First we show the following lemma.

\begin{lemma}
We have, for each expert $i$,
\[
 \Pr(\text{$\Aa$ transitions with a bad index of $i$})
 \le p^{1/\alpha-1}
   +2(1-p)\Pr(\text{$\Aa$ transitions with $i$}).
\]
\end{lemma}
\begin{proof}
Fix $i$. For each index $j$, let $v_j$ be
the probability that $\Aa$ transitions with expert $i$ conditioned
on $r_i=j$. Note that $v_j$ decreases as $j$ increases, by coupling
the randomness of \svtr{}, the choices of $r_{i'}$ for $i'\ne i$, and all other randomness.
For every $2\le j\le1/\alpha$, we have
\[
 \Pr[r_i=j]v_j=(1-p)\Pr[r_i\le j]v_j
 \le(1-p)\sum_{j'\le j}\Pr[r_i=j']v_{j'}
 \le(1-p)\Pr(\text{$\Aa$ transitions with $i$}).
\]
The bad indices are fixed by the gains and baseline gain function,
independently of these fresh random choices. For $j=1$, we instead use
$\Pr[r_i=1]v_1\le p^{1/\alpha-1}$. Adding up these bounds over the
at most two bad indices proves the lemma.
\end{proof}

Adding up over all experts, we get
\[
 \Pr(\text{$\Aa$ transitions with any bad index})
 \le Np^{1/\alpha-1}+2(1-p).
\]
\begin{lemma}
If the answers of this run's two sparse-vector mechanisms are accurate
and $\Aa$ fails, then it either transitioned with a bad index or its
recursive run $\Aa'$ failed.
\end{lemma}
\begin{proof}
Suppose otherwise, and that $\Aa$ stopped after transitioning with a
good index, the recursive run did not fail, and the answers of this
run's two sparse-vector mechanisms were accurate.
At the transition time $t^*$, we have
\[
 r^*\alpha\ell+\alpha\ell/16
 \le G_{t^*}^{i^*}-G_{t^*}^*
 \le r^*\alpha\ell+3\alpha\ell/16+1
 <(r^*+1)\alpha\ell.
\]
The lower bound follows from the positive answer of \svtr{}, and the
upper bound from the preceding round's negative answer (or the zero
initial advantage). Every earlier round also has advantage strictly
below $(r^*+1)\alpha\ell$. Consequently $t_{r^*}\le t^*<t_{r^*+1}$.
Since $r^*$ is good,
\[
 t_{r^*+1}\le\min(\twT,t_{r^*}+\lfloor\twT/2\rfloor)
 \le t^*+\twT'.
\]
At $t_{r^*+1}$, the stopping query exceeds its threshold by at least
$\alpha\ell/8$, so accuracy forces a positive answer if the run has
not already stopped. Thus there are two possible reasons that $\Aa$
may have stopped: either \svstop{} returned true or $\Aa'$ stopped.

If \svstop{} returned true at time $t$, then
$G_t^{i^*}-G_t^*\ge(r^*+13/16)\alpha\ell$. Subtracting the transition
upper bound gives
\[
 G_{(t^*,t]}^{i^*}-G_{(t^*,t]}^*
 \ge5\alpha\ell/8-1\ge\alpha\ell/2.
\]
We can then bound
\begin{align*}
 \ES[G_t^\Aa]-G_t^*
 &=(\ES[G_{(t^*,t]}^{\Aa'}]-G_{(t^*,t]}^*)
      +(\ES[G_{t^*}^\Bb]-G_{t^*}^*)\\
 &\ge\ES[G_{(t^*,t]}^{\Aa'}]-G_{(t^*,t]}^*-c\\
 &\ge\ES[G_{(t^*,t]}^{\Bb'}]-8\sqrt{\twT'}-\frac{32r^2\ln(64r)\log\twT'}{\e_{\mathrm A}}-G_{(t^*,t]}^*-c\\
 &\ge G_{(t^*,t]}^{i^*}-G_{(t^*,t]}^*
      -10\sqrt{\twT'}-\frac{32r^2\ln(64r)(1+\log\twT')}{\e_{\mathrm A}}-c\\
 &\ge\alpha\ell/2-c-8\sqrt\twT-\frac{32r^2\ln(64r)\log\twT}{\e_{\mathrm A}},
\end{align*}
where we used property~\ref{item:gain-always-dp} of $\Aa'$ and
\eqref{eq:gain-i-star-dp}.
So $\Aa$ does not fail, a contradiction.

On the other hand, if $\Aa'$ stopped, then since $\Aa'$ did not fail,
we may bound
\begin{align*}
 \ES[G_t^\Aa]-G_t^*
 &=(\ES[G_{(t^*,t]}^{\Aa'}]-H^*_{t-t^*})
      +(\ES[G_{t^*}^\Bb]-G_{t^*}^*)\\
 &\ge-c'+\alpha\ell/2-8\sqrt{\twT'}-\frac{32r^2\ln(64r)\log\twT'}{\e_{\mathrm A}}
      +(\ES[G_{t^*}^\Bb]-G_{t^*}^*)\\
 &=\alpha\ell/2-c-10\sqrt{\twT'}-\frac{32r^2\ln(64r)(1+\log\twT')}{\e_{\mathrm A}}\\
 &\ge\alpha\ell/2-c-8\sqrt\twT-\frac{32r^2\ln(64r)\log\twT}{\e_{\mathrm A}},
\end{align*}
again contradicting the assumption that $\Aa$ fails.
\end{proof}

By induction, property~\ref{item:gain-dp} of $\Aa'$ bounds its failure probability by $(\log\twT')/16r\le(\log\twT-1)/16r$. The probability that either of this run's two sparse-vector mechanisms gives an inaccurate answer is at most $1/2rT^3$. By the preceding lemma, $\Aa$ can fail only if one of these answers is inaccurate, it transitions with a bad index, or $\Aa'$ fails. A union bound over these three events gives a failure probability of at most
\[
 \frac1{2rT^3}+Np^{1/\alpha-1}+2(1-p)
 +\frac{\log\twT-1}{16r}
 \le\frac{\log\twT}{16r}.
\]
This proves property~\ref{item:gain-dp} and completes
the proof of the proposition.
\end{proof}

\subsection{Main algorithm}\label{sec:main-dp}

Now we show how to use \cref{prop:main-dp} to get an algorithm.
The full algorithm is given in \cref{alg:main-dp}.

Call the different top-level runs of \textsc{HarvestGainDP} \emph{epochs}. Retain the limit of $2r$ successive values of $L$, now with
$2^{11}rs/\alpha$ epochs
for each value of $L$, so that
\[
 n_{\mathrm{epochs}}=2^{12}r^2s/\alpha=2^{22}r^3s(s+\log r)
\]
is an upper bound on the number of epochs.
Set
\begin{equation}\label{eq:dp-initial-scale}
 L_0=2^{77}\left(
 \sqrt Tr^2s(s+\log r)\sqrt{\log(r+s)}
 +\frac{r^9s^2(s+\log r)^3\log(r+s)}\e\right).
\end{equation}
For each value of $L$,
use the privacy parameters
\begin{equation}\label{eq:dp-budgets}
 \e_{\mathrm H}=\frac{\e rL_0}{6n_{\mathrm{epochs}}mL},\qquad
 \e_{\mathrm A}=\frac{\e L_0}{24n_{\mathrm{epochs}}L},\qquad
 \esv=\frac{\e L_0}{12n_{\mathrm{epochs}}L}.
\end{equation}
Here $\e_{\mathrm H}$ and $\e_{\mathrm A}$ are the scalar-tree privacy parameters
in the sampled baseline and recursive two-expert Hedge instances,
respectively.

Let $a_t^i=\ES[G_t^{\text{alg}}]-G_t^i+L_0$ be the shifted advantage
after averaging over $\Ss$. As in the nonprivate algorithm, we start with
$L=L_0$, a lower bound on all the shifted advantages. We will work to
increase all the shifted advantages to at least $2L$, then double $L$
and repeat. We will show that, with high probability
over $\Rr$, these shifted advantages remain nonnegative throughout
the algorithm. Averaging over the exceptional event will then give
the expected regret bound. We assume that $L_0<T$, as the result is
trivial otherwise.

Say we are at the beginning of one such stage (at time $t_0$), with some $L\ge L_0$.

Define the multiplicative weights distribution $\Dd$ at time $t_0$
with parameter $\eta=8s/L$:
\[
 \Dd(i)\propto\exp(-\eta a^i_{t_0}).
\]
Also, define the softmin of the shifted advantages, which will serve as our potential function:
\[
 S_t=-\frac1\eta\ln\!\left(\sum_i\exp(-\eta a_t^i)\right).
\]
We assume that this value initially satisfies
\begin{equation}\label{eq:dp-softmin-invariant}
 S_{t_0}\ge7L/8.
\end{equation}
At the beginning of the algorithm, this follows from the definition of the shifted advantages, and below we show that it is restored whenever $L$ is doubled.

\begin{algorithm}[!ht]
\caption{\textsc{MainDP}: differentially private main algorithm, including \textsc{BoostAdvantageDP}}
\label{alg:main-dp}
\begin{algorithmic}[1]
\Procedure{BoostAdvantageDP}{$t_0,L$}
  \Require $t_0$ is current time; $L\ge L_0$
  \State $\eta\gets8s/L$; $\ell\gets L/(64rs)$.
  \State Set $\e_{\mathrm H},\e_{\mathrm A},\esv$ as in \eqref{eq:dp-budgets} for the current value of $L$.
  \State Set $\Dd(i) \propto \exp(-\eta a^i_{t_0})$
  \State Sample a multiset $I=(i_1,\dots,i_m)$ of $m$ experts independently from $\Dd$
  \State Subscribe to every expert in $I$
  \State $G^*_t\gets \max_{j\in I}G^j_{(t_0,t]}$
  \State Initialize $\Bb$ as private multiplicative weights on the experts in $I$ with horizon $T$ and scalar-tree privacy parameter $\e_{\mathrm H}$
  \State $\twTrem\gets T-t_0$
  \State Run $\Call{HarvestGainDP}{\ell, \twTrem, G^*, \Bb}$ until it stops (or the remaining time elapses)
\EndProcedure
\Procedure{MainDP}{}
  \State Set $L_0$ as in \eqref{eq:dp-initial-scale}.
  \If{$L_0\ge T$}
    \State Subscribe to one fixed expert, follow it for $T$ rounds, and return.
  \EndIf
  \State $L\gets L_0$.
  \For{$2r$ iterations}
    \For{$2^{11}rs/\alpha$ epochs}
      \State Let $t_0$ be the current time; return if $t_0=T$.
      \State $\Call{BoostAdvantageDP}{t_0,L}$.
    \EndFor
    \State $L\gets2L$.
  \EndFor
  \State Follow the first subscribed expert for all remaining rounds.
\EndProcedure
\end{algorithmic}
\end{algorithm}

Now, pick $m$ samples $I=\{i_1,\dots,i_m\}$ from $\Dd$, and subscribe to those experts. For a fixed time $t$, choose $u_t$ such that $\Pr_{i\sim\Dd}[G^i_{(t_0,t]}>u_t]\le q$ and $\Pr_{i\sim\Dd}[G^i_{(t_0,t]}\ge u_t]\ge q$. Then
\begin{equation*}
\Pr\left[\max_{j\in I}G^j_{(t_0,t]}<u_t\right]\le(1-q)^m\le e^{-mq}\le1/(4T^3),
\end{equation*}
where the probability is over the random choice of $I$.
By a union bound over all times and over all samplings, with probability at least $1-1/4T$, the best expert in $I$ is always beaten by at most $q$ mass of experts (where mass is measured under $\Dd$). We assume henceforth that this is the case.

Let $G^*_t=\max_{j\in I}G^j_{(t_0,t]}$. Let $\Bb$ be the private multiplicative weights algorithm of \cref{lem:hedge-dp} on the experts in $I$, run with scalar-tree privacy parameter $\e_{\mathrm H}$, and set
\begin{equation*}
 \cH=2\sqrt{T\ln m}
       +\frac{32r^2\ln(32mr)}{\e_{\mathrm H}}.
\end{equation*}
Then, for every stopping time $t$ independent of $\Ss$,
\begin{equation}\label{eq:gain-bb-2-dp}
 \ES[G_{(t_0,t]}^\Bb]\ge G_t^*-\cH.
\end{equation}
For $\twT\le T$, we have $8\sqrt\twT+\frac{32r^2\ln(64r)\log\twT}{\e_{\mathrm A}}\le8\sqrt T+\frac{32r^3\ln(64r)}{\e_{\mathrm A}}$. Using $\ln(32mr)\le16\log(r+s)$ and $\ln(64r)\le4\log(r+s)$, the choice of $L_0$ gives
\begin{align}
 \cH+8\sqrt T+\frac{32r^3\ln(64r)}{\e_{\mathrm A}}
 &\le16\sqrt{T\log(r+s)}
       +\frac{2^{13}rn_{\mathrm{epochs}}m\log(r+s)}{\e}\frac{L}{L_0}\notag\\
 &\le\frac{\alpha\ell}{16}.\label{eq:dp-error-bound}
\end{align}
The choice of $L_0$ also gives
\begin{equation*}
 \asv=\frac{2^8(r+s)}{\esv}
 \le\frac{\alpha\ell}{16}.
\end{equation*}
There are at most $T$ top-level runs, since each consumes at least one round. By property~\ref{item:stopping-dp} and a union bound, its conclusion holds in every run with probability at least $1-T^{-2}$. We assume henceforth that this is also the case. All sampling and stopping decisions use only $\Rr$, so the stopping times are independent of $\Ss$.

By the earlier argument, simultaneously for every $t$, $G^*_t\ge G^i_{(t_0,t]}$ for all but a $q$ fraction of the experts, where the experts are weighted by $\Dd$. Let $J_t=\{i:G^i_{(t_0,t]}>G^*_t\}$; we then have $\Dd(J_t)\le q$.
Now, run the algorithm $\Aa$ of \cref{prop:main-dp} using $G^*,\Bb$, and $c=\cH$, with time horizon $\twT$ equal to the remaining time, and with $\ell=L/(64rs)$. The choice of $L_0$ gives $\alpha\ell\ge\max(8,16\asv)$, as required. We will bound the change in $S$ after $\Aa$ stops (say at time $t$). We have
\begin{align*}
S_t - S_{t_0}
&= -\f{1}{\eta} \ln\!\p{ \sum_i \exp(-\eta a^i_t)} + \f{1}{\eta} \ln\!\p{ \sum_i \exp(-\eta a^i_{t_0})} \\
&= -\f{1}{\eta} \ln\!\paf{ \sum_i \exp(-\eta a^i_t) }{ \sum_i \exp(-\eta a^i_{t_0})} \\
&= -\f{1}{\eta} \ln\!\paf{ \sum_i \exp(-\eta (a^i_t - a^i_{t_0})) \cdot \exp(-\eta a^i_{t_0}) }{ \sum_i \exp(-\eta a^i_{t_0})} \\
&= -\f{1}{\eta} \ln \E_{i \sim \Dd} \exp(-\eta (a^i_t - a^i_{t_0})) \\
&= -\f{1}{\eta} \ln \E_{i \sim \Dd} \exp(-\eta (\ES[G^\Aa_{(t_0, t]}] - G^i_{(t_0, t]})).
\end{align*}
For $i\notin J_t$, we have $G^i_{(t_0,t]}\le G^*_t$. For $i\in J_t$, properties \ref{item:stopping-dp} and \ref{item:gain-always-dp}, together with $2\ell\log\twT+1\le4r\ell$ and \eqref{eq:dp-error-bound}, give
\begin{equation*}
 G^i_{(t_0,t]}-\ES[G^\Aa_{(t_0,t]}]\le4r\ell+\alpha\ell/16.
\end{equation*}
Since $\eta(4r\ell+\alpha\ell/16)\le1$, the exponential term is at most $e$ for $i\in J_t$. Splitting the sum into $i\notin J_t$ and $i\in J_t$ as before gives
\begin{equation}\label{eq:softmin-bound-dp}
 \begin{split}
 e^{-\eta(S_t-S_{t_0})}
 &=\sum_i\Dd(i)e^{\eta(G^i_{(t_0,t]}-\ES[G^\Aa_{(t_0,t]}])}\\
 &\le\sum_{i\notin J_t}\Dd(i)e^{\eta(G^*_t-\ES[G^\Aa_{(t_0,t]}])}
      +e\sum_{i\in J_t}\Dd(i)\\
 &\le e^{\eta(G^*_t-\ES[G^\Aa_{(t_0,t]}])}+eq.
 \end{split}
\end{equation}

Now, we analyze what happens if $\Aa$ fails and what happens if it does not fail. If $\Aa$ does not fail, then property~\ref{item:gain-dp} and \eqref{eq:dp-error-bound} give
\begin{equation*}
 \ES[G^\Aa_{(t_0,t]}]-G^*_t\ge\alpha\ell/2-\alpha\ell/16=7\alpha\ell/16,
\end{equation*}
so \eqref{eq:softmin-bound-dp}, together with $q=\eta\alpha\ell/2^7$, gives
\begin{equation*}
 e^{-\eta(S_t-S_{t_0})}\le e^{-7\eta\alpha\ell/16}+e\eta\alpha\ell/2^7\le e^{-\eta\alpha\ell/4},
 \qquad S_t-S_{t_0}\ge\alpha\ell/4,
\end{equation*}
where we used $e^{-7x/16}+ex/2^7\le e^{-x/4}$ for $0<x\le1$, with $x=\eta\alpha\ell=\alpha/8r\le1$.
On the other hand, if $\Aa$ fails, property \ref{item:gain-always-dp} and \eqref{eq:dp-error-bound} still give
\begin{equation*}
 \ES[G^\Aa_{(t_0,t]}]-G^*_t\ge-\alpha\ell/16,
\end{equation*}
so \eqref{eq:softmin-bound-dp} gives
\begin{equation}\label{eq:dp-small-decrease}
 e^{-\eta(S_t-S_{t_0})}\le e^{\eta\alpha\ell/16}+e\eta\alpha\ell/2^7\le e^{\eta\alpha\ell/8},
 \qquad S_t-S_{t_0}\ge-\alpha\ell/8,
\end{equation}
where we used $e^{x/16}+ex/2^7\le e^{x/8}$ for $x>0$, with $x=\eta\alpha\ell$.
This last bound holds throughout each run.

For the current run of $\Aa$, let $\qfail$ denote its failure probability (conditioned on everything that has happened prior to this run). By property \ref{item:gain-dp}, we have $\qfail\le1/16\le1/8$. With (conditional) probability at least $1-\qfail$, $\Aa$ does not fail and therefore (if $\Aa$ does stop) $S_t-S_{t_0}$ increases by at least $\alpha\ell/4$, and with the remaining conditional probability, $S_t-S_{t_0}$ decreases by at most $\alpha\ell/8$. Thus, applying Azuma--Hoeffding (\cref{lem:azuma-hoeffding}) to the failure indicators, as we repeat this process (each time updating $\Dd$ and resampling $I$), the value of $S_t$ will (with high probability) never go below $L/2$ at the ends of these runs and eventually, after $2^{11}rs/\alpha$ stopped runs with the same value of $L$, go above $2L$. As in the nonprivate proof, the concentration event has probability at least $1-1/4T$ simultaneously for all values of $L$ used by the algorithm.

If an instantiation of \cref{prop:main-dp} ever fails to stop, then \eqref{eq:dp-small-decrease} gives $S_t-S_{t_0}\ge-\alpha\ell/8>-L/4$. Thus the final shifted advantage against every expert is positive, which already gives the desired regret bound.

Once $S_t\ge2L$, the inequality $S_t\le\min_ia^i_t$ gives $\min_ia^i_t\ge2L$. We now double $L$, thus halving $\eta$. With the new value of $\eta$,
\[
S_t\ge\min_ia^i_t-\frac{\ln N}{\eta}
\ge2L-\frac L4=\frac{7(2L)}8,
\]
restoring \eqref{eq:dp-softmin-invariant}. We can therefore repeat the process. Eventually (after at most $2r$ iterations) we will get to $L>4T>2(T+L_0)$, which is impossible (since it implies $S_t>T+L_0$). Thus the fallback is never reached on this event. Taking a union bound over all the failure probabilities discussed gives a total failure probability at most $1/2T+T^{-2}\le3/4T$. On the complementary event $\ES[R]\le L_0$, and $R\le T$ always, so averaging over $\Rr$ gives $\E[R]\le L_0+1$.

It remains to count the number of experts to which we subscribe. Each run of \textsc{BoostAdvantageDP} subscribes to at most $m$ sampled experts, and the corresponding run of \textsc{HarvestGainDP} subscribes to at most $2r$ additional experts. Thus the total number of distinct experts which are ever used is at most
\begin{equation*}
 n_{\mathrm{epochs}}(m+2r)\le2^{45}r^6s(s+\log r)^2.
\end{equation*}

\subsection{Privacy analysis} \label{sec:privacy-analysis}

First we will analyze the augmented transcript consisting of the samples
$I$, all outputs of \svtr{} and \svstop{}, and the independent choices
of the $r_i$'s. This transcript determines the experts and stopping times
picked by \textsc{HarvestGainDP}. Then, we will analyze the privacy of
the instances of private Hedge (\cref{lem:hedge-dp}) conditioned on
this transcript.

We begin with the samples. Fix the preceding transcript, which determines
$t_0$, $L$, and $\eta$.
At the start of each epoch, we draw $m$ elements of $I$ independently from $\Dd$. Up to a factor common to every expert, $\Dd(i)\propto\exp(\eta G^i_{t_0})$, so each draw is an instance of the exponential mechanism with score $G^i_{t_0}$ and sensitivity $1$, and is therefore $2\eta$-DP~\cite[Theorem~3.10]{DworkRoth14}. For each value of $L$,
there are at most $n_{\mathrm{epochs}}/2r$ epochs, each drawing $m$ samples.
Since $2\eta=16s/L$, their total privacy cost for this value of $L$ is at most
\[
 \frac{n_{\mathrm{epochs}}}{2r}m(2\eta)
 =\frac{8n_{\mathrm{epochs}}ms}{rL}
 \le\frac{\e L_0}{6L},
\]
by the choice of $L_0$. Since $L$ starts at $L_0$ and doubles, summing over the values used by the algorithm gives a total cost at most
\[
 \sum_L\frac{\e L_0}{6L}\le\frac\e3.
\]

For each threshold test, fix the preceding transcript. The epoch's
reference $G^*$, a maximum over the fixed sample $I$, has sensitivity
at most one. Each recursive reference is a difference of two values of
this $G^*$, since the subtractions at successive recursive steps cancel,
so its sensitivity is at most two. An expert's interval gain has
sensitivity one, so the stated sensitivity four suffices for every query.

Each epoch contains at most $2r$ harvesting runs, since the horizon
halves at each recursive step. Each run uses at most two sparse-vector
instances. With at most $n_{\mathrm{epochs}}/2r$ epochs for each value of
$L$, this gives at most $2n_{\mathrm{epochs}}$ instances.
By \cref{lem:sparse-vector} and \eqref{eq:dp-budgets}, their total privacy
cost for this value of $L$ is at most
\[
 2n_{\mathrm{epochs}}\esv=\frac{\e L_0}{6L}.
\]
Summing over the successive values of $L$ gives a total cost at most
\[
 \sum_L\frac{\e L_0}{6L}\le\frac\e3.
\]
By interleaved basic composition~\cite[Theorem~1.8]{VadhanWang21}, the augmented
transcript is $(2\e/3)$-differentially private.

It remains to analyze the private Hedge instances. Fix the same augmented
transcript for two inputs differing in one round's gains. This fixes the
experts and starting and ending times of every run. Since the transcript
does not use $\Ss$, the private Hedge instances retain their independent
randomness.

We analyze the private Hedge instances in the order they are initialized,
conditioning on the full mixed prediction sequences of earlier instances.
With these predictions fixed, changing one round's expert gains changes
a baseline's gain only in that round, by at most $1$. Thus
\cref{lem:tree-aggregation} applies to each input gain sequence.
The Hedge predictions are postprocessing of the noisy sums, so basic
composition lets us add the privacy parameters of all copies of the
prefix-sum mechanism.

For each value of $L$, the sampled baselines use at most
$n_{\mathrm{epochs}}m/2r$ copies of the prefix-sum mechanism of
\cref{lem:tree-aggregation}: one per sampled expert in each epoch.
Each harvesting run initializes at most one recursive Hedge instance,
using two copies of the prefix-sum mechanism, so the same count as for
sparse vector gives at most $2n_{\mathrm{epochs}}$ such copies.
By \eqref{eq:dp-budgets}, the two
contributions to the privacy cost are at most
\[
 \frac{n_{\mathrm{epochs}}m}{2r}\e_{\mathrm H}
 =\frac{\e L_0}{12L},\qquad
 2n_{\mathrm{epochs}}\e_{\mathrm A}
 =\frac{\e L_0}{12L}.
\]
Adding these contributions and summing over the successive values of
$L$ gives
\[
 \sum_L\left(\frac{\e L_0}{12L}
 +\frac{\e L_0}{12L}\right)\le\frac\e3.
\]

We have bounded the privacy cost of the augmented transcript and, for
each fixed transcript, the predictions of all private Hedge instances.
Basic composition gives a total cost of at most $2\e/3+\e/3=\e$.
The predictions, including mixture samples and the fixed fallback,
are postprocessing of these outputs, proving the claimed privacy.

\clearpage
\section{Lower bounds}\label{sec:lower-bound}
In this section, we prove lower bounds on the number of subscriptions needed to obtain small regret against oblivious and adaptive adversaries.

For oblivious adversaries, we formalize the repeated-halving example from \cref{sec:overview-examples}.

\begin{thm}\label{thm:lowerbound}
For $N,T\ge2$, any algorithm with expected regret at most $T/2$ against every oblivious adversary must subscribe to $\Omega(\min(\log N,T))$ distinct experts in expectation on some input.
\end{thm}

\begin{proof}
Let $k=\min(\lfloor\log N\rfloor,T)$. Divide the $T$ rounds into $k$ consecutive blocks whose lengths differ by at most one, so each block has length at most $2T/k$. Initially, $2^k$ experts are active. At each block boundary, a uniformly random half of the active experts remain active. Active experts gain $1$ per round, and all other experts gain $0$. We draw all the active sets in advance, so the adversary is oblivious. At least one expert remains active throughout and gains $T$.

Consider an expert when the algorithm first subscribes to it. If it is no longer active, it never gains again. Otherwise, even if the algorithm knows the current active set, the expert survives each subsequent boundary with probability $1/2$. Thus it remains active for at most two blocks in expectation, counting the current block, and its conditional expected gain after the subscription is at most $4T/k$.

The algorithm's total gain is at most the sum of the gains earned after their first subscriptions by all subscribed experts; this also holds for mixed predictions. Taking expectations, its expected gain is at most $4T/k$ times its expected number of subscriptions. Since its expected regret is at most $T/2$ and the best expert gains $T$, its expected gain is at least $T/2$. It therefore makes at least $k/8$ subscriptions in expectation. Averaging over the active sets gives a fixed oblivious input with this expected subscription count, proving the theorem.
\end{proof}

Next, we prove a stronger lower bound for adaptive adversaries.
\begin{thm}\label{thm:lowerbound-adaptive}
For $2 \le T \le N$, any algorithm with expected regret at most $T/2$ against every adaptive adversary must subscribe to $\Omega(T)$ distinct experts in expectation on some input.
\end{thm}
\begin{proof}
The adversary assigns loss one to every previously played expert and
loss zero to every other expert.  Formally, let $A_t$ be the expert
played in round $t$ and let $S_t=\{A_s:s<t\}$. In round $t$, the
adversary sets
\[
\ell_t(j)=\mathbf{1}\{j\in S_t\}, \qquad j\in[N].
\]
This choice depends only on actions taken before round $t$.
Since $|S_T|\le T-1<N$, some expert was never played in the first
$T-1$ rounds and therefore has zero cumulative loss. The learner, on
the other hand, incurs loss zero on the first play of each expert and
loss one on every subsequent play. Thus, if $D$ is the number of
distinct experts played, the learner's regret is exactly $R_T=T-D$.
Taking expectations gives
\[
\mathbb{E}[D]=T-\mathbb{E}[R_T]\ge T/2.
\]
Every expert played requires a subscription, proving the claim.

\end{proof}

\subsection*{Acknowledgements}
We would like to thank Daogao Liu for several research discussions during early phases of this work.

\subsection*{AI Methodology}
The problem formulation, and all the results in this work were derived over several years using classical tools such as whiteboards, markers, and video-conferencing software. No AI tools were involved in proving these results. We used AI tools such as Claude Opus 5.5 and GPT 6 Astra to aid in exposition and selecting parameters to optimize bounds. All AI-generated writing was extensively proof-read and updated by the authors, and the authors take full responsibility for all the text including the references.
\bibliographystyle{alpha}
\bibliography{references}

\crefalias{section}{appendix}
\appendix

\section{Private Online Optimization in Fixed Dimension}
\label{app:oco}
In this section, we prove \cref{cor:oco}. Let $\mathcal K\subseteq\mathbb R^d$ be a set of diameter at most $1$, and let each loss $f_t:\mathcal K\to[0,1]$ be $1$-Lipschitz; neither $\mathcal K$ nor the losses need to be convex.

\paragraph{Discretization.}
Let $\delta=1/T$, and let $\mathcal N\subseteq\mathcal K$ be a maximal set of points that are pairwise more than $\delta$ apart. By maximality, every $x\in\mathcal K$ is within distance $\delta$ of some point of $\mathcal N$. The balls of radius $\delta/2$ centered at the points of $\mathcal N$ are disjoint and are contained in the ball of radius $1+\delta/2$ centered at any fixed point of $\mathcal K$, so comparing volumes gives
\[
N=|\mathcal N|\le\left(\frac{1+\delta/2}{\delta/2}\right)^d=(2T+1)^d,
\qquad\text{hence}\qquad
\log N\le d\log(3T).
\]
The same volume bound shows that every such set is finite, so a maximal one exists.

\paragraph{Reduction.}
Treat each point $y\in\mathcal N$ as an expert with gain $g^y_t=1-f_t(y)\in[0,1]$ in round $t$, run the algorithm of \cref{thm:main-dp} on these $N$ experts, and in each round play the point of the expert it selects. The gains of round $t$ depend only on $f_t$, so the induced gain sequence is fixed in advance whenever the loss sequence is, and the adversary remains oblivious. For the same reason, two loss sequences that differ in a single round induce gain sequences that differ in a single round. The points played are post-processing of the predictions of the experts algorithm, so the resulting algorithm is $\eps$-differentially private.

\paragraph{Regret.}
In each round, the learner's loss is one minus the gain of the expert it follows. For every $x\in\mathcal K$, choose $y\in\mathcal N$ with $\|x-y\|\le\delta$; since each $f_t$ is $1$-Lipschitz,
\[
\sum_{t=1}^Tf_t(y)\le\sum_{t=1}^Tf_t(x)+T\delta=\sum_{t=1}^Tf_t(x)+1.
\]
Hence the expected regret relative to the best point of $\mathcal K$ exceeds the expected regret of the experts algorithm relative to the best expert by at most $1$. Substituting $\log N\le d\log(3T)$ into the bound of \cref{thm:main-dp} gives $\log N(\log N+\log\log T)=O(d^2\log^2T)$ and $\log^2N(\log N+\log\log T)^3=O(d^5\log^5T)$, so the expected regret is $\widetilde O(d^2\sqrt T+d^5/\eps)$, where $\widetilde O$ hides factors polylogarithmic in $T$ and $d$. Finally, the algorithm runs in time polynomial in $N$ and $T$, that is, $T^{O(d)}$.

\end{document}